%% file: preprint.tex
\documentclass[twoside,11pt]{article}
\PassOptionsToPackage{dvipsnames,svgnames,x11names}{xcolor} 

\usepackage[nohyperref]{styles/jmlr2e}
\usepackage{hyperref}
\hypersetup{
  colorlinks   = true, 
  urlcolor     = black, 
  linkcolor    = blue, 
  citecolor    = blue, 
  filecolor    = black 
}

\usepackage{tikz}
\usepackage{moresize}
\usepackage{pgfplots}
\usepackage{wrapfig}
\pgfplotsset{compat=1.17}
\pgfplotstableset{col sep=comma}

\usepackage[ruled,linesnumbered]{algorithm2e}

\usepackage{amsmath, amssymb, amsfonts}
\usepackage[dvipsnames,svgnames,x11names]{xcolor}

\usepackage{stmaryrd}

\usepackage{enumitem}

\def \kl {{D_\mathrm{KL}}}
\def \klemp {{\tilde{D}_\mathrm{KL}}}

\def \Rmax {r_{\rm \scriptscriptstyle +}}
\def \Rmin {r_{\rm \scriptscriptstyle -}}
\def \Qmax {q_{\rm \scriptscriptstyle +}}
\def \Qmin {q_{\rm \scriptscriptstyle -}}

\def \mat {\mathrm{mat}}
\def \vect {\mathrm{vec}}
\def \diag {\mathrm{diag}}
\def \rank {\mathrm{rank}}

\def \fibVd {\bbf^{\scriptscriptstyle \rm V}_d}
\def \fibUd {\bbf^{\scriptscriptstyle \rm U}_d}
\def \fibV {\bbf^{\scriptscriptstyle \rm V}}
\def \fibU {\bbf^{\scriptscriptstyle \rm U}}
\def \FibVd {\bbF^{\scriptscriptstyle \rm V}_d}
\def \FibUd {\bbF^{\scriptscriptstyle \rm U}_d}
\def \FibV {\bbF^{\scriptscriptstyle \rm V}}
\def \FibU {\bbF^{\scriptscriptstyle \rm U}}

\def \bbPtr {\breve{\bbP}}
\def \bbQtr {\breve{\bbQ}}
\def \tenbPtr {\breve{\tenbP}}
\def \tenbQtr {\breve{\tenbQ}}
\def \tenbRtr {\breve{\tenbR}}
\def \ccalQtr {\breve{\ccalQ}}
\def \ccalQptr {\breve{\ccalQ}'}
\def \bblambdatr {\breve{\bblambda}}

\def \be {\begin{equation*}}
\def \ee {\end{equation*}}
\def \bi {\begin{itemize}[align=parleft, leftmargin=*] \item}
\def \ei {\end{itemize}}

\input{styles/mysymbol.sty}

\newtheorem{myassumption}{\bf Assumption}

\usepackage{lastpage}
\jmlrheading{XX}{2027}{1-\pageref{LastPage}}{01/27; Revised
X/XX}{X/XX}{XX-XXXX}{Madeline Navarro, Sergio Rozada, Antonio G. Marques, and Santiago Segarra}

\ShortHeadings{Low-Rank Tensors for Estimating Multi-Dimensional Markov Models}{Navarro, Rozada, Marques, and Segarra}
\firstpageno{1}

\begin{document}

\pgfplotsset{compat=1.17}
\pgfplotstableset{col sep=comma}
\tikzset{every mark/.append style={scale=1.5, solid}, font=\footnotesize}
\pgfplotsset{
    width=1.05\textwidth,
    legend style={
        font=\ssmall ,  
        inner xsep=1pt,
        inner ysep=1pt,
        nodes={inner sep=1pt}},
    legend cell align=left,
	every axis/.append style={line width=0.5pt},
	every axis plot/.append style={line width=1.25pt},
    every axis y label/.append style={yshift=-5pt}
}

\title{Low-Rank Tensors for Estimating\\Multi-Dimensional Markov Models}

\author{\name Madeline Navarro \email m.navarro@northeastern.edu \\
       \addr Department of Electrical and Computer Engineering\\
       Northeastern University\\
       Boston, MA 02115-5000, USA
       \AND
       \name Sergio Rozada \email sergio.rozada@urjc.es \\
       \addr Department of Signal Theory and Communications\\
       Rey Juan Carlos University\\
       Madrid, Spain
       \AND
       \name Antonio G. Marques \email antonio.garcia.marques@urjc.es \\
       \addr Department of Signal Theory and Communications\\
       Rey Juan Carlos University\\
       Madrid, Spain
       \AND
       \name Santiago Segarra \email segarra@rice.edu \\
       \addr Department of Electrical and Computer Engineering\\
       Rice University\\
       Houston, TX 77005-1827, USA}

\editor{TBD}

\maketitle


\begin{abstract}%
    We propose a \emph{low-rank tensor model for representing Markov chains on multi-dimensional state spaces}.
    Estimating Markov chains in data-scarce settings can be simplified through structural priors such as low rankness.
    Additionally, states that correspond to multi-dimensional data can be naturally modeled via tensors.
    We thus present a model for Markov chains based on low-rank tensors.
    Critically, not only does this intuitively simplify model structure, but we also show that a sufficiently low-rank tensor of co-occurrence probabilities necessitates Markov chain reversibility.
    We then present a maximum-likelihood approach to recover such models via tensor decomposition.
    We further \black{derive} high-probability performance guarantees for our method that depend on tensor structure.
    We also provide an efficient and provably convergent block-randomized proximal gradient descent algorithm to estimate Markov chains.
    Empirical results on synthetic and real-world data demonstrate that our proposed method recovers multi-dimensional transition dynamics more efficiently than conventional, matrix-based methods, both in terms of sample complexity and parameter efficiency.
    We further analyze individual dimensions of our estimated Markov chains to highlight the benefits of our approach for interpretation.
\end{abstract}


\section{Introduction}\label{S:intro}

Markov chains are a fundamental class of probability models for dynamical systems~\citep{douc2018markov}. 
Besides being simple and intuitive for memory-based processes, Markov chains are also highly effective for modeling real-world systems, including biomolecular processes, traffic flow, and many control systems~\citep{perezhernandez2013identifications, benson2017spaceyrandomwalk, singh1994Reinforcementlearningsoft}.
\black{The defining property of a Markov chain is Markovianity, that is, the future is independent of the past given the present, \black{eliminating the need for it to retain all history}.
In fact,} Markovianity is the foundation for systems in reinforcement learning and control theory~\citep{bertsekas2019reinforcement},
where the underlying dynamics governing an environment are typically modeled as Markov decision processes (MDPs), where changes depend only on actions and the current state of the system~\citep{bertsekas2019reinforcement}.

\black{Since \black{the} behavior of a system is typically unknown, a relevant problem is to estimate Markov chains from observations of dynamical systems~\citep{weber2005robust}.} 
Recovering Markov chains accurately can improve representations of time-varying processes, which in turn can greatly facilitate decision-making for model-based reinforcement learning and dynamic programming~\citep{wang2023live}. 
\black{However, temporal dependencies between observations render the recovery of the Markov chain much more challenging than typical estimation problems where the observations are i.i.d.~\citep{deng2011optimal, wolfer2024geometric}.} 
Because Markov chains quickly become infeasible to estimate due to their increased complexity, an attractive approach is to simplify their structure with assumptions.

\black{Indeed, real-world systems often have simpler dynamics than they initially appear, \black{such as molecular states tending to change infrequently and traffic flows exhibiting recurring temporal patterns}~\citep{perezhernandez2013identifications, benson2017spaceyrandomwalk}.}
Common approaches to reduce chain complexity include state aggregation and lumpability, which assume that states can be partitioned based on similar dynamical behavior~\citep{singh1994Reinforcementlearningsoft}. 
\black{Both correspond to low-rank assumptions in the matrix of transition probabilities. Consequently, low-rank matrix estimation has become a widely used approach for learning Markov chains~\citep{deng2012model, hsu2012spectral, li2018estimation, zhu2022learning}.}  
Even if states cannot be directly partitioned, it can be advantageous to associate states with a lower-dimensional latent space via matrix decomposition~\citep{hsu2012spectral,grelier2022learning}. 
\black{However, the above works assume that all states can be treated equally and independently and exploit the fact that some of them exhibit similar dynamical behavior. }
\black{If, however, the states themselves are dependent \black{such that they share} some structural similarity, low-rank matrix models may lead to inaccurate simplifications.}

\black{Some classes of Markov models permit simplifications while allowing some structural dependence between states.}
For example, higher-order Markov models enable greater flexibility through multi-step \black{temporal} dependence~\citep{zhang2023max}. 
\black{Alternatively, multiple Markov processes can be related, where states across processes have dependencies both within and across chains~\citep{chang1996full}.
One example includes stochastic automata networks (SANs), which assumes relationships among a set of Markov chains such that changing the state of one chain may alter the dynamics of another~\citep{plateau2000stochastic}.}
This type of model includes multiple chains operating on the same state space, say for multi-agent dynamical systems or switching among a set of Markov chains~\citep{mossel2005learning, kressner2014lowrank}.
While the above are suitable for specific scenarios, we consider one of the most ubiquitous settings for dependent states, in which a single Markov chain resides on a \emph{multi-dimensional} state space.
\black{In such a scenario, each dimension often delivers its own influence on dynamics. Dependence can then arise when states share values of some dimensions while differing in others.}

In particular, we employ {\it low-rank tensors to model Markov chains on multi-dimensional state spaces}.
Multivariate data is the rule rather than the exception, yet much remains to be understood about how multi-dimensionality affects dynamics~\citep{liu2019multivariate, liu2020multidimensional}. 
\black{In fact, tensors provide a natural representation of multivariate data~\citep{liu2019multivariate}, hence many works have exploited their structure to characterize multivariate probability distributions~\citep{kargas2018tensors}. However, few have explored their implications for probability models arising in dynamical systems.}
\black{Here, we employ tensor decompositions for Markov chains in particular.}
This introduces practical advantages, as our low-rank representation reduces the amount of data needed for recovering an unknown chain.
Moreover, decomposing a tensor describing a multi-dimensional space allows us to interpret dynamical behavior at individual dimensions.
Importantly, we also uncover a novel relationship between tensor structure and Markov chain behavior.
More specifically, our contributions are as follows.
\begin{itemize}[left= 10pt .. 20pt, noitemsep]
    \item[(i)]
    We propose a {\it tensor-based model for multi-dimensional Markov chains via low-rank tensor decomposition}, which yields multiple advantages in model simplification, interpretable analysis across dimensions, and, most notably, guarantees of Markov chain behavior based on tensor rank.
    \item[(ii)]
    We present an {\it efficient, provably convergent gradient descent approach} to estimate a low-rank tensor modeling a Markov chain from an observed trajectory.
    \item[(iii)]
    We demonstrate the benefits of our tensor model and optimization algorithm through both {\it high-probability estimation error bounds and synthetic and real-world simulations} highlighting the discussed advantages.
\end{itemize}


\section{Preliminaries}\label{S:prelim}

We next introduce Markov chains and tensors, followed by an overview of past works that naturally lead to our approach.

\subsection{Markov models}\label{Ss:markov}
We consider a Markov chain modeling the likelihoods of transitioning between pairs of states in a finite state space $\ccalS$ of $I := |\ccalS|$ total states.
Any trajectory $\{ \bbs_n \}_{n=0}^N$ on $\ccalS$ satisfies the Markovian property:
Transitioning to the next state depends only on the previous state, that is, $\mbP[\bbs_n | \bbs_0,\dots,\bbs_{n-1}] = \mbP[\bbs_n|\bbs_{n-1}]$ for all $n \in [N] := \{1,2,\dots, N\}$~\citep{douc2018markov}.
Thus, a Markov chain is completely characterized by its \textit{transition probability matrix} $\bbP \in [0,1]^{I \times I}$ with $\bbP(\bbs,\bbs') = \mbP[\bbs' | \bbs]$, where $(\bbs,\bbs') \in \ccalS \times \ccalS$ selects the entry of $\bbP$ corresponding to the given pair of states.
Since each row of $\bbP$ denotes a conditional distribution over $\ccalS$, we have that $\bbP \bbone = \bbone$.

We further introduce some crucial properties of Markov chains.
We consider chains that are \emph{ergodic}, which guarantees the existence of a unique stationary distribution $\bbr \in [0,1]^I$ that represents a probability distribution over $\ccalS$, with $\bbr(\bbs) = \mbP[\bbs]$ as the likelihood of being in state $\bbs \in \ccalS$. \black{The distribution $\bbr$ is stationary because it remains invariant under the chain, that is, $\bbr^\top\bbP=\bbr^\top$~\citep{douc2018markov}.
From $\bbP$ and $\bbr$, we can compute the joint probabilities that any pair of states occurs consecutively in the matrix $\bbQ := \diag(\bbr)\bbP \in [0,1]^{I\times I}$, where $\bbQ(\bbs,\bbs') = \mbP[\bbs,\bbs'] = \bbP(\bbs,\bbs')\bbr(\bbs)$.
The matrix $\bbQ$ defines a probability matrix, and its key difference with respect to $\bbP$ is that \black{$\bbQ(\bbs,\bbs')$} represents the joint probability of $\bbs$ and $\bbs'$, whereas \black{$\bbP(\bbs,\bbs')$} represents the conditional distribution of $\bbs'$ given $\bbs$.}
Marginalizing the joint distribution in $\bbQ$ over either dimension yields $\bbQ\bbone = \bbQ^\top \bbone = \bbr$, while $\bbone^\top \bbQ\bbone = 1$.
Moreover, a Markov chain is \emph{reversible} if the joint probability of a trajectory $\bbr(\bbs_0)\prod_{n=1}^N \bbP(\bbs_{n-1},\bbs_n)$ is equal to the joint probability of its time-reversed version $\bbr(\bbs_N) \prod_{n=1}^N \bbP( \bbs_n,\bbs_{n-1} )$, so likelihoods of trajectories are not dependent on direction.
\black{Equivalently, reversibility holds if and only if $\bbr(\bbs) \bbP(\bbs,\bbs') = \bbr(\bbs') \bbP(\bbs',\bbs)$ for all $\bbs,\bbs'\in\ccalS$, which corresponds to $\bbQ = \bbQ^\top$.}
Finally, for convergence analysis, we define the \emph{spectral gap} of $\bbP$~\citep{wolfer2019minimax}. 

\begin{definition}\label{def:spec_gap}
    Given $\bar{\bbQ} = \frac{1}{2}(\bbQ + \bbQ^\top)$,
    the right spectral gap of $\bbP$ exists and is defined as $1-\rho_+$ if $\rho_+ < 1$ for
    \alna{
        \rho_+ :=
        \sup
        \big\{
            \bbh^\top \bar{\bbQ} \bbh:
            \bbh \in \reals^{I},
            (\bbh\circ\bbh)^\top\bbr=1,
            \bbh^\top\bbr=0
        \big\},
    \nonumber}
    where $\circ$ denotes the Hadamard (elementwise) product.
\end{definition}

The spectral gap is related to the mixing time of $\bbP$, or how many samples of a trajectory must occur until its elements follow the distribution $\bbr$.
Since $(1,\bbone)$ is the leading right-eigenpair of $\bar{\bbP} := \diag^{-1}(\bbr) \bar{\bbQ}$, the spectral gap can be seen as the difference between the largest generalized eigenvalue of $\bar{\bbP}$ and the second largest $\rho_+$~\citep{zhu2022learning,jiang2018bernsteins}.
To see this, observe that if $\bbh$ attains the supremum defining $\rho_+$, then $(\rho_+,\bbh)$ is a generalized eigenpair of $\bar{\bbP}$ since $\bar{\bbQ} = \diag(\bbr) \bar{\bbP}$.
Intuitively, a larger spectral gap indicates faster mixing, as smaller non-principal eigenvalues imply simpler structure in $\bbP$~\citep{deng2011optimal}.

\subsection{Tensors}\label{Ss:tensors}

To represent multi-dimensional states, we employ multi-way arrays, or tensors.
We denote a generic $D$-way tensor as $\tenbX \in \reals^{I_1\times \cdots \times I_D}$ with a total of $I = \prod_{d=1}^D I_d$ entries.
\black{For brevity, if} $\ccalS = [I_1]\times\cdots\times[I_D]$ denotes a $D$-dimensional space, we equivalently write $\tenbX \in \reals^{\ccalS}$.
For $\bbs = [s_1,\dots,s_D]^\top \in \ccalS$ such that $s_d \in [I_d]$ for any $d\in[D]$, we select the corresponding tensor entry via $\tenbX(\bbs)$, where $\bbs$ represents a state in space $\ccalS$.
Common operations can be extended to tensors, such as the inner product of two tensors $\langle \tenbX,\tenbY \rangle = \sum_{\bbs} \tenbX(\bbs) \tenbY(\bbs)$.

Key to our work is the canonical polyadic decomposition (CPD)~\citep{sidiropoulos2017tensor}, for which we write a tensor $\tenbX \in \reals^{\ccalS}$ as the sum of the smallest possible number of rank-one tensors, 
\alna{
    \tenbX(\bbs)
    &~=~&
    \sum_{k=1}^K \bblambda(k) \prod_{d=1}^D \bbA_d(s_d,k)
    \quad
    \forall~ \bbs \in \ccalS,
\label{eq:PARAFAC}}
where $\bblambda\in\reals^K$ contains weights for each term and $\ccalA = \{ \bbA_d \}_{d=1}^D$ are called the \textit{factor matrices} of $\tenbX$.
\black{For convenience, for any vector $\bbx \in \reals^K$ and set $\ccalY$ of $D$ matrices with $K$ columns each, we let $\llbracket \bbx,\ccalY \rrbracket$ represent the sum of $K$ $D$-way outer products of columns of matrices in $\ccalY$ scaled by entries of $\bbx$.
Then, we can denote the CPD of $\tenbX$ in~\eqref{eq:PARAFAC} as $\tenbX = \llbracket \bblambda, \ccalA \rrbracket$.}
Intuitively, the CPD of a tensor $\tenbX$ measures its complexity, where $K := \rank(\tenbX)$ is the {\it tensor rank} of $\tenbX$, that is, the smallest number of rank-one tensors required to reconstruct $\tenbX$.
Moreover, the factor matrices $\ccalA$ capture complexity at each dimension, which we measure via Kruskal ranks~\citep{sidiropoulos2000uniqueness}, where the Kruskal rank $k_{\bbA}$ of a matrix $\bbA$ is the \black{largest} number such that any subset of $k_{\bbA}$ columns is linearly independent. 
An aspect that will be critical to our analysis is that, unlike matrices, decomposing a tensor $\tenbX$ via~\eqref{eq:PARAFAC} can be unique under some conditions, in which case $\tenbX$ is identifiable~\citep{kargas2018tensors}.
If the decomposition in~\eqref{eq:PARAFAC} is unique, then the properties of $\tenbX$ can be determined solely by the structure of $\bblambda$ and $\ccalA$.
\black{More specifically, given the latent factor $\bblambda$ and factor matrices $\ccalA = \{ \bbA_d \}_{d=1}^D$, we say that the CPD $\tenbX = \llbracket \bblambda, \ccalA \rrbracket$ is \emph{essentially unique} if all decompositions of $\tenbX$ belong to the set
\alna{
    \Big\{
        \llbracket \hblambda, \hat{\ccalA} \rrbracket
        \,\mid\,
        \hblambda = \bbPi^\top \bblambda, ~
        \hbA_d = \bbA_d \bbPi, ~
        \bbPi \in \ccalM
    \Big\},
\label{eq:essent_unique_set}}
where $\ccalM$ denotes the set of valid permutation matrices.
In other words, we consider the CPD of a tensor $\tenbX$ unique if all decompositions of $\tenbX$ are equivalent up to a common permutation of factor matrix columns and latent factor weights.}

While we espouse higher-order representations, we may also need to reorganize entries of a tensor into a matrix or vector, which can be conveniently represented using the CPD.
For a $D$-way tensor $\tenbX \in \reals^{\ccalS}$ with $\ccalS = [I_1] \times  \cdots \times [I_D]$, its $d$-mode matrix unfolding $\mat_d(\tenbX)\in\reals^{I/I_d \times I_d}$ for $I = \prod_{d=1}^D I_d$ has rows that correspond to choosing entries at all dimensions but $d$, while columns correspond to entries of the $d$-th dimension $[I_d]$, and its vectorization $\vect(\tenbX)\in\reals^{I}$ rearranges all entries to a vector.
Formally, given the CPD $\tenbX = \llbracket \bblambda, \ccalA\rrbracket$, these are
\alna{
    \mat_d(\tenbX)
    :=\!
    \bigg(\bigodot_{c\neq d} \bbA_c \bigg) \bbLambda \bbA_d^\top,
    ~
    \vect(\tenbX) 
    :=\!
    \bigg(\bigodot_{d=1}^D \bbA_d \bigg) \bblambda,
\nonumber}
where $\bbLambda := \diag(\bblambda)$, $\odot$ denotes the Khatri-Rao product, and the $s_d$-th column of $\mat_d(\tenbX)$ corresponds to all entries of $\tenbX$ with the $d$-th dimension fixed at $s_d \in [I_d]$.

Finally, as we are interested in transitions between pairs of multi-dimensional states, we specify the setting of $2D$-way tensors $\tenbX \in \reals^{I_1 \times \cdots \times I_D \times I_1 \times \cdots \times I_D}$, also written as $\tenbX \in \reals^{\ccalS \times \ccalS}$.
In this case, we introduce alternative notation to denote the CPD of $\tenbX = \llbracket \bblambda, \ccalA, \ccalA' \rrbracket$, where $\ccalA = \{ \bbA_d \}_{d=1}^D$ and $\ccalA' = \{ \bbA'_d \}_{d=1}^D$ partition the $2D$ factor matrices of $\tenbX$ into two sets.
We also let $\mat(\tenbX)$ without the specified mode represent the $I \times I$ matricization of $\tenbX$, that is, 
\vspace{-0.1cm}
\alna{
    \mat(\tenbX)
    :=
    \bigg(\bigodot_{d=1}^D \bbA_d \bigg) \bbLambda
    \bigg(\bigodot_{\black{d=1}}^{\black{D}} \bbA_d' \bigg)^\top.
\nonumber}

\subsection{Related work}\label{Ss:related}

\black{In data-scarce settings, many approaches estimate Markov chains by imposing structural priors, including sparsity~\citep{douc2018markov} and, of particular relevance to this work, low \black{rankness}.
\black{It is considerably easier to estimate low-rank Markov chains.}
\black{For example, enforcing this structure in the transition probability matrix $\bbP$ yields methods with lower sample requirements.}
Low-rank structure is also intrinsic to alternative \black{Markovian systems} such as hidden Markov models (HMMs), where the observed model can be sufficiently described by a smaller underlying system~\citep{deng2011optimal,deng2012model,hsu2012spectral}.
These benefits also extend to MDPs, which helps at reducing sample and computational complexity for reinforcement learning tasks~\citep{agarwal2020flambe,rozada2024tensor}.}

\black{Multivariate data are often more naturally represented using tensors rather than matrices~\citep{fasino2020ergodicity}. This has motivated the development of myriad techniques for low-rank tensor decompositions~\citep{sidiropoulos2017tensor}, including those that enforce coupled dimensions~\citep{flores2022coupled}, 
symmetries~\citep{anandkumar2014tensor}, and non-negativity~\citep{friedlander2008computing, qi2016semialgebraic}.}
\black{The most relevant methods are those that} estimate multivariate distributions as probability tensors~\citep{kargas2018tensors, yeredor2019maximum}.
\black{Many approaches have been proposed to estimate joint probability mass functions (PMFs) or cumulative distribution functions (CDFs)~\citep{kargas2018tensors,yeredor2019maximum,flores2022coupled}. These include efficient algorithms~\citep{yilmaz2012algorithms}, mixture models~\citep{yilmaz2010probabilistic}, and methods for automatic rank determination~\citep{cheng2022rethinking}.
}

\black{For Markov chains, tensor decompositions have been considered but remain relatively underexplored.}
\black{For example, some have applied them to interactions of multiple dependent Markov chains.}
This includes stochastic automata networks~\citep{georg2023low,fourneau2008discrete, kressner2014lowrank},
multiple chains on the same state space \citep{chang1996full, dalessandro2018tensor}, higher-order models~\citep{fasino2020ergodicity, zhang2023max},
or even MDPs~\citep{ni2023learninga, tsai2021tensor, rozada2025solving}.
The transition probabilities in the above Markov models are collected in a tensor, whose dimensions correspond to sub-chains.
Differently from these works on {\it multiple dependent chains}, we focus on a {\it single} chain over a {\it multi-dimensional state space}.
Previous works also represent multivariate Markov models as tensors for traffic management~\citep{liu2019multivariate, liu2024tensortrainbased}
and sustainability networks~\citep{liu2020multidimensional, liu2024tensortrainbased}; however, these neither impose low rankness nor explore properties of the chain via tensor decompositions.

\section{Tensor representation of Markov models}\label{S:markov_tensor}

We propose to model Markov chains on multi-dimensional state spaces via tensors.
In particular, we consider a finite $D$-dimensional state space $\ccalS := \ccalS_1 \times \cdots \times \ccalS_D$, where $\ccalS_d := [I_d]$ for every $d\in[D]$, \black{for a total number of states $I := \prod_{d=1}^D I_d$.}
\black{States are therefore multidimensional vectors $\bbs=[s_1,\dots,s_D]^\top\in\ccalS$, and the Markov chain is characterized by transition probabilities of the form $\mbP[\bbs'\mid\bbs]$.}
We collect the transition probabilities as a $2D$-way tensor $\tenbP \in [0,1]^{\ccalS \times \ccalS}$, so that $\tenbP(\bbs,\bbs') = \mbP[\bbs'|\bbs]$ for all $\bbs,\bbs'\in\ccalS$.
Analogously, we define the stationary probability tensor $\tenbR \in [0,1]^{\ccalS}$ and joint probability tensor $\tenbQ \in [0,1]^{\ccalS \times \ccalS}$.
Note that the chain can be written in matrix form via $\bbP = \mat(\tenbP)$, $\bbQ = \mat(\tenbQ)$, and $\bbr = \vect(\tenbR)$.
\black{As in the matrix case, ergodicity allows the stationary distribution to be recovered by marginalizing either state variable of the joint distribution, $\tenbR(\bbs) = \sum_{\bbs'\in\ccalS} \tenbQ(\bbs,\bbs') = \sum_{\bbs'\in\ccalS} \tenbQ(\bbs',\bbs)$ for all $\bbs \in \ccalS$.}
\black{\black{Analogously,} the other properties established in the previous section for matrix representations of Markov chains carry over to the tensor setting.}
For a tensor Markov chain to be reversible, we require that $\tenbQ(\bbs,\bbs')=\tenbQ(\bbs',\bbs)$ for any pair of states $\bbs,\bbs'$.
We can also pose an equivalent tensorial definition of $\rho_+$ as
\alna{
    \rho_+ :=
    \sup\bigg\{ &&
        \frac{1}{2}
        \sum_{\bbs,\bbs'}
        \tenbH(\bbs) \tenbH(\bbs')
        \big( \tenbQ(\bbs,\bbs') + \tenbQ(\bbs',\bbs) \big)
        :
    ~~~~
&\nonumber\\[-.15cm]&
    &&
    \langle \tenbH\circ\tenbH, \tenbR \rangle = 1, \,
    \langle \tenbH, \tenbR \rangle = 0 \,
    \bigg\}.
\nonumber}
Not only is this Markov chain tensor representation natural for multi-dimensional state spaces, but we will also show that it yields multiple advantages: interpretability with respect to dynamics at each dimension, tensor-based guarantees for reversibility, and improvements in Markov chain estimation in multi-dimensional settings.

We next present the crux of our tensor-based Markov model: the CPD of the joint probability tensor $\tenbQ = \llbracket \bblambda, \ccalQ, \ccalQ' \rrbracket$, 
\alna{
    \tenbQ(\bbs,\bbs')
    &\,=&
    \sum_{k=1}^K
    \bblambda(k)
    \prod_{d=1}^D
    \bbQ_d( s_d, k )
    \bbQ_d'( s_d', k )
    ~\,
    \forall 
    \bbs,\bbs' \in \ccalS,
\label{eq:Q_cpd}}
which yields a multi-linear probabilistic model of co-occurrences, where the dimensions across both the current $\bbs$ and next state $\bbs'$ are decoupled via a latent factor $\bblambda$.
\black{Moreover, since $\tenbQ$ is a joint probability tensor, it admits a decomposition of the form~\eqref{eq:Q_cpd} in which $\bblambda$ and the columns of the factor matrices in $\ccalQ$ and $\ccalQ'$ are valid discrete probability distributions, which is equivalent to a naive Bayes decomposition of the joint distribution $\tenbQ$~\citep[Prop.~1]{kargas2018tensors}.
The number of terms in such a decomposition is lower bounded by the nonnegative rank of $\tenbQ$, which may exceed $\rank(\tenbQ)$.
Throughout, we consider the case in which the CPD of $\tenbQ$ admits this probabilistic form, so that $K = \rank(\tenbQ)$.}
In particular, $\bblambda(k) = \mbP[k]$ represents the distribution of a latent factor over $[K]$ and the factor matrices $\bbQ_d(s_d,k) = \mbP[s_d|k]$, $\black{\bbQ'_d(s'_d,k) }= \mbP[s'_d | k]$ are conditional distributions over states at each dimension given the latent factor~\citep{kargas2018tensors}.
\black{We adopt this probabilistic parameterization throughout.}
While many interesting decompositions characterize tensor structure, such as the Tucker or tensor-train decompositions~\citep{sidiropoulos2017tensor}, we emphasize the CPD as it is well studied for analyzing joint PMFs such as $\tenbQ$~\citep{kargas2018tensors, yeredor2019maximum}, which we relate to the transition probabilities in $\tenbP$.
Moreover, we will show how~\eqref{eq:Q_cpd} allows us to present reversibility guarantees based on tensor rank and identifiability in Section~\ref{Ss:reversibility} and interpret the Markov chain at subsets of dimensions in Section~\ref{Ss:dimensions}.
Finally, we demonstrate theoretically in Section~\ref{Ss:problem} and empirically in Section~\ref{S:sim} that estimating a multi-dimensional chain requires less data when $\tenbQ$ is low rank.


\black{Recall that by stationarity we have that $\tenbR(\bbs) = \sum_{\bbs'\in\ccalS} \tenbQ(\bbs,\bbs') = \sum_{\bbs'\in\ccalS} \tenbQ(\bbs',\bbs)$ for all $\bbs \in \ccalS$. 
Therefore, substituting the CPD of $\tenbQ$ into either of the marginalizations, we derive $\tenbR(\bbs)$ for each $\bbs\in\ccalS$ as}
\alna{
    \tenbR(\bbs)
    =
    \sum_{k=1}^K \bblambda(k) 
    \prod_{d=1}^D
    \black{\bbQ_d(s_d, k)}
    =
    \sum_{k=1}^K \bblambda(k) 
    \prod_{d=1}^D
    \black{\bbQ'_d(s_d, k)}.
&\nonumber\\[-.4cm]&
\label{eq:R_cpd}}
Note that while $\tenbR = \llbracket \bblambda, \ccalQ \rrbracket = \llbracket \bblambda, \ccalQ' \rrbracket$, the rank of $\tenbR$ may be lower than $K$, thus the decomposition in~\eqref{eq:R_cpd} may not be the CPD of $\tenbR$.
Then, with both $\tenbQ$ in~\eqref{eq:Q_cpd} and $\tenbR$ in~\eqref{eq:R_cpd}, we can recover $\tenbP$ via the chain rule of probability as
\alna{
    \tenbP(\bbs,\bbs')
    &~=~&
    \frac{\tenbQ(\bbs,\bbs')}{ \tenbR(\bbs) }
    \qquad
    \forall \bbs,\bbs' \in \ccalS.
\label{eq:P_cpd}}
Unlike other approaches that encourage low-rankness in the transition probability matrix $\bbP=\mat(\tenbP)$~\citep{deng2011optimal,li2018estimation, zhu2022learning,hsu2012spectral, deng2012model, wolfer2024geometric}, we align with those that consider the low-rank decompositions of the joint probability matrix $\bbQ$~\citep{zhang2019spectral}, where we decompose the tensor $\tenbQ$.
Furthermore, we will show in the sequel that \textit{tensor low rankness of $\tenbQ$ implies matrix low rankness of $\bbP$}, which is the usual assumption for low-rank Markov chain estimation~\citep{zhang2019spectral}.
We also show when it is more suitable to estimate $\tenbQ$ instead of $\tenbP$ for maximum likelihood estimation.

In the following subsections, we elaborate on the implications of our model, which are both theoretical and practical.
\black{We first relate the tensor model $\tenbQ$ to the matrix models of $\bbQ$ and $\bbP$, and show that assuming low rankness in $\tenbQ$ has direct rank implications for both $\bbQ$ and $\bbP$. We then relate tensor rank to Markov chain reversibility, showing in particular that \emph{a sufficiently low-rank joint probability tensor necessitates reversibility.}}
In terms of practicality, we also demonstrate how to isolate Markov chains at selected dimensions, allowing separate interpretations with reduced computation when $\tenbQ$ has a low enough rank.

\black{
\subsection{Low-rank tensor and matrix models}\label{Ss:matrix-tensor-models}

We begin by establishing a relation between the tensor model in~\eqref{eq:Q_cpd} and the more conventional matrix-based representation of a Markov chain. In particular, we define
\alna{
    \bbL := \bigodot_{d=1}^D \bbQ_d,
    \quad
    \bbL' := \bigodot_{d=1}^D \bbQ'_d,
    \quad
    \bbLambda := \diag(\bblambda).
\label{eq:matrix_factors}}
Then, matricizing the joint probability tensor in~\eqref{eq:Q_cpd} yields
\alna{
    \bbQ
    =
    \mat(\tenbQ)
    =
    \bbL\bbLambda\bbL'^\top,
\label{eq:Q_matrix_factorization}}
\black{whose rank is at most $\rank(\tenbQ) = K$.}
Moreover, since \black{$\bbr=\bbL\bblambda = \bbL' \bblambda$} and
$\bbP=\diag(\bbr)^{-1}\bbQ$, the transition probability matrix can be
written as
\alna{
    \bbP
    =
    \diag(\bbL\bblambda)^{-1}
    \bbL\bbLambda\bbL'^\top
    \black{=
    \diag(\bbL'\bblambda)^{-1}
    \bbL\bbLambda\bbL'^\top}.
\label{eq:P_matrix_factorization}}
Since the stationary distribution of an ergodic Markov chain is strictly
positive, $\diag(\bbr)$ is invertible. Therefore, it holds that
$\rank(\bbP)=\rank(\bbQ)$, \black{that is}, low  rankness of $\bbQ$ implies low rankness of $\bbP$.

Although we model the joint probability tensor $\tenbQ$ through a CPD, this does not replace the matrix-based description of the Markov chain.
Instead, the tensor model imposes \black{a different kind of} structure on the rank and factorization of $\tenbQ$, \black{which can have} direct implications for the matrix representations $\bbQ$ and $\bbP$.
We next show that, under conditions ensuring the identifiability of $\tenbQ$, its tensor rank is inherited by both matrices.

\begin{theorem}\label{thm:tensor_matrix_rank}
    Given the CPD
    $\tenbQ=\llbracket\bblambda,\ccalQ,\ccalQ'\rrbracket$ defined in~\eqref{eq:Q_cpd}, assume that $\rank(\tenbQ)=K\geq2$, $D\geq2$, and that the Kruskal ranks of its factors satisfy
    \alna{
        \sum_{d=1}^D
        \left(
        k_{\bbQ_d}
        +
        k_{\bbQ'_d}
        \right)
        \geq
        2K+2D-1.
\label{eq:Q_identifiability_cond}}
    Then, the CPD of $\tenbQ$ is \black{essentially unique}. Furthermore, if we also have that
    \alna{
        \min\Bigg(
        \sum_{d=1}^D k_{\bbQ_d},
        \sum_{d=1}^D k_{\bbQ'_d}
        \Bigg)
        \geq
        K+D-1,
\label{eq:Q_matrix_rank_cond}}
    then, it follows that
    \alna{
        \rank(\bbP)
        =
        \rank(\bbQ)
        =
        \rank(\tenbQ)
        =
        K.
\label{eq:tensor_matrix_rank}}
\end{theorem}

The proof can be found in Appendix~\ref{app:thm_tensor_matrix_rank_proof}.
The first condition in Theorem~\ref{thm:tensor_matrix_rank} is the classical Kruskal condition for the identifiability of the CPD of $\tenbQ$.
\black{Because $\rank(\bbQ) = \rank(\bbP)$ according to~\eqref{eq:Q_matrix_factorization} and ~\eqref{eq:P_matrix_factorization},~\eqref{eq:Q_matrix_factorization} also shows that $\rank(\tenbQ) = K$ upper bounds both matrix ranks $\rank(\bbQ)$ and $\rank(\bbP)$.
Then, the second condition~\eqref{eq:Q_matrix_rank_cond} ensures that both $\bbL$ and $\bbL'$ have full column rank $K$, hence the equality in~\eqref{eq:tensor_matrix_rank}.
Hence, the tensor low rankness of $\tenbQ$ implies the matrix low rankness of $\bbP$, which is commonly assumed or imposed in low-rank Markov chain estimation.
The result in~\eqref{eq:tensor_matrix_rank} therefore allows us to directly relate the tensor rank of $\tenbQ$ to popular assumptions on the matrix rank of $\bbP$, which we accomplish due to the identifiability guarantees provided by tensor decompositions (see Appendix~\ref{app:thm_tensor_matrix_rank_proof}).
Note that connecting $\rank(\tenbQ)$ and $\rank(\bbP)$ requires both conditions~\eqref{eq:Q_identifiability_cond} and~\eqref{eq:Q_matrix_rank_cond}, as neither implies the other.
Intuitively, this is because the identifiability of $\tenbQ$ indicates that the tensor is not redundant in its representation, while $\rank(\bbP) = K$ indicates that $\bbP$ is as expressive as it can be in terms of rank.}

Theorem~\ref{thm:tensor_matrix_rank} establishes a direct connection between the tensor and matrix representations of a Markov chain. Beyond these connections, the tensor representation also allows us to characterize dynamical properties of the Markov chain, as we will cover next.
}

\subsection{Low rankness implies reversibility}\label{Ss:reversibility}

\black{We next show that ergodicity has stronger implications in a sufficiently low-rank regime. In particular, we identify conditions under which the two decompositions in \eqref{eq:R_cpd} of the stationary probability tensor $\tenbR$ induced by marginalizing $\tenbQ$ must coincide. This forces $\tenbQ(\bbs,\bbs')=\tenbQ(\bbs',\bbs)$ for all $\bbs,\bbs'\in\ccalS$ and therefore guarantees reversibility.}

\begin{theorem}\label{thm:reversibility}
    \black{Given the CPD $\tenbQ=\llbracket\bblambda,\ccalQ,\ccalQ'\rrbracket$ defined in~\eqref{eq:Q_cpd}, assume that the coefficients in $\bblambda$ are distinct, that $\rank(\tenbQ)=K\geq2$, \black{$D\geq3$}, and that the Kruskal ranks of its factors satisfy}
    \alna{
        \max\Bigg( \sum_{d=1}^D k_{\bbQ_d}, \sum_{d=1}^D k_{\bbQ'_d} \Bigg) \geq 2K + D - 1.
    \label{eq:krusk_cond}}
    Then we have that
    \begin{itemize}
        \item[(i)] $\tenbQ$ and $\tenbR = \llbracket \bblambda,\ccalQ \rrbracket = \llbracket \bblambda,\ccalQ' \rrbracket$ both have tensor rank $K$ with unique decompositions; and
        \item[(ii)] $\ccalQ=\ccalQ'$, therefore the Markov chain is reversible.
    \end{itemize}
\end{theorem}

The proof can be found in Appendix~\ref{app:thm1_proof}.
\black{
Theorem~\ref{thm:reversibility} reveals an explicit relationship between tensor rank and Markov chain behavior. Condition~\eqref{eq:krusk_cond} guarantees that one of the $K$-term decompositions of $\tenbR$ induced by marginalizing $\tenbQ$ is identifiable. Since stationarity yields $\tenbR=\llbracket\bblambda,\ccalQ\rrbracket=\llbracket\bblambda,\ccalQ'\rrbracket$, \black{essential uniqueness} implies that $\ccalQ$ and $\ccalQ'$ can differ only by a common column permutation \black{(see Section~\ref{Ss:tensors})}. The assumption that the coefficients in $\bblambda$ are distinct eliminates this ambiguity, yielding $\ccalQ=\ccalQ'$ and, consequently, reversibility.
\textcolor{black}{Moreover, the regime \black{defined by the conditions of Theorem~\ref{thm:reversibility}} necessarily corresponds to a particularly low tensor rank relative to the size of the state space. Indeed, since $k_{\bbQ_d}\leq I_d$ and $k_{\bbQ'_d}\leq I_d$ for every $d\in[D]$, condition~\eqref{eq:krusk_cond} can only hold if $K\leq \frac{1}{2}(\sum_{d=1}^D I_d-D+1)$. Thus, the rank admissible under Theorem~\ref{thm:reversibility} grows at most linearly with the cardinalities of the individual dimensions. Consequently, for multi-dimensional state spaces, the theorem characterizes a highly structured low-rank regime in which the joint probabilities are not expressive enough to encode directional behavior.}
\black{Naturally, this regime is relatively strict, as any tensor whose CPD violates~\eqref{eq:krusk_cond} can have decompositions of $\tenbR$ that are not identifiable and therefore may not guarantee $\ccalQ=\ccalQ'$. 
This is to be expected since most tensors are not reversible, and the purpose of Theorem~\ref{thm:reversibility} is not to describe a property of most matrices. 
Rather, we establish a novel connection between \emph{tensor structure} and \emph{dynamical behavior}.}
Hence, the model can still represent non-reversible chains while retaining the low-rank matrix implications established in Theorem~\ref{thm:tensor_matrix_rank}.
}

\subsection{Markov chains at selected dimensions}\label{Ss:dimensions}

Beyond theoretical analysis of Markov chains, the CPD of $\tenbQ$ also has practical uses.
Given the CPD of a low-rank $\tenbQ = \llbracket \bblambda,\ccalQ,\ccalQ' \rrbracket$, we can isolate Markov chains at any selected subset of dimensions with reduced computational complexity.
To see this, observe that we may recover the Markov chain for a single dimension $d\in[D]$ by marginalizing $\tenbQ$ over all dimensions but one.
To do so, if $\bbQ^{(d)}$ and $\bbr^{(d)} =\bbQ^{(d)}\bbone$ denote the joint and stationary probabilities at dimension $d$, then 
\alna{
    \bbQ^{(d)}(s_d,s_d')
    =
    \sum_{\substack{s_c, s_c' \in \ccalS_c \\ c\neq d}}
    \tenbQ(\bbs,\bbs'),
\nonumber}
\black{for all $s_d,s_d'\in\ccalS_d$, where the sum marginalizes over all components of $\bbs$ and $\bbs'$ except the fixed entries $s_d$ and $s_d'$.}
We require complexities of $\ccalO(I_d^2 \prod_{c\neq d} I_c^2) = \ccalO(I^2)$ and $\ccalO(I_d^2)$ to compute $\bbQ^{(d)}$ and $\bbr^{(d)}$, respectively.
However, we may instead use $\tenbQ = \llbracket \bblambda,\ccalQ,\ccalQ' \rrbracket$ to obtain $\bbQ^{(d)} = \bbQ_d\bbLambda\bbQ_d^{\prime\top}$ and $\bbr^{(d)} = \bbQ_d\bblambda = \bbQ_d' \bblambda$ with computational complexities of $\ccalO(KI_d^2)$ and $\ccalO(KI_d)$, respectively.
This is a substantial reduction, as the low-rank structure replaces the full $\prod_{c\neq d} I_c^2$ factor over the remaining dimensions with the rank $K$.
We can also interpret dynamics at each dimension by analyzing factor matrices separately~\citep{dalessandro2018tensor}.
For example, we can compare dynamical behavior of the current and next state at dimension $d$ via $\bbQ_d$ and $\bbQ'_d$, respectively.

\section{Estimating Markov tensors}\label{S:optim}

We next consider the task of estimating the multi-dimensional Markov chain from an observed trajectory.
\black{We use the following notation throughout: $\tenbPtr$ denotes the true transition tensor, $\ttenbP$ its empirical counterpart, and $\htenbP$ its estimate. We use analogous \black{accents} for the remaining tensors and related objects.}
We first present an optimization-based approach to recover its joint probability tensor $\tenbQtr$, to which we apply~\eqref{eq:R_cpd} and~\eqref{eq:P_cpd} to approximate $\tenbPtr$.
We further provide an efficient, provably convergent algorithm for estimating $\tenbQtr$.

\subsection{Problem formulation}\label{Ss:problem}

Given a trajectory $\ccalX = \{\bbs_n\}_{n=0}^N$ of $N$ transitions on $\ccalS$ \black{with $\bbs_0$ sampled from the stationary distribution $\tenbRtr$}, we aim to recover the transition probability tensor $\tenbPtr$ of its Markov chain.
To this end, we consider a two-stage approach: First, we estimate the CPD of its joint probability tensor $\tenbQtr = \llbracket \bblambdatr, \ccalQtr, \ccalQptr \rrbracket$; second, we apply~\eqref{eq:R_cpd} and then~\eqref{eq:P_cpd} to approximate $\tenbRtr$ and subsequently $\tenbPtr$.
We therefore obtain estimates of $\bblambdatr$, $\ccalQtr$, and $\ccalQptr$ via \black{negative log-likelihood minimization} given the trajectory $\ccalX$, which is a common and well-studied approach for approximating tensors that represent joint PMFs~\citep{yeredor2019maximum}.

\black{To be specific, let $\ttenbQ$ represent the empirical tensor of observed frequencies of co-occurrences obtained from $\ccalX$,
\alna{
    \ttenbQ(\bbs,\bbs') 
    ~:=~
    {\textstyle\frac{1}{N}}
    \big| \big\{
        n\in[N]
        \,| ~
        \bbs_{n-1}=\bbs, \,
        \bbs_{n}=\bbs'
    \big\} \big|,
\label{eq:Q_emp}}
then we obtain an estimate $\htenbQ$ \black{by solving}}
\alna{
    & \min_{\bblambda, \ccalQ, \ccalQ'} ~& 
    \ccalL(\tenbQ,\tenbR,\tenbR')
    :=
    f(\tenbQ) + h(\tenbR,\tenbR')
&\nonumber\\&
    &\mathrm{s.t.} \quad &
    \tenbQ = \llbracket \bblambda, \ccalQ, \ccalQ' \rrbracket, \quad 
    \tenbR = \llbracket \bblambda, \ccalQ \rrbracket, \quad 
    \tenbR' = \llbracket \bblambda, \ccalQ' \rrbracket,
&\nonumber\\&
    &&
    \bbone^\top \bblambda = 1, ~~~
    \bbQ_d^\top \bbone = \bbQ_d^{\prime\top} \bbone = \bbone, 
&\nonumber\\&
    &&
    \bblambda \in [\alpha,\beta]^K, ~ 
    \bbQ_d, \bbQ'_d \in [\alpha,\beta]^{I_d \times K}
    ~~~ \forall d\in [D]
\label{eq::negll}
}
for a regularized negative log-likelihood objective $\ccalL$ with
\alna{
    & f(\tenbQ)
    ~:=~&
    -\frac{1}{N}
    \sum_{n=1}^N
    \log \tenbQ(\bbs_{n-1},\bbs_n )
&\nonumber\\&
    &~=~&
    - \sum_{\bbs, \bbs'} \ttenbQ(\bbs, \bbs') \log \tenbQ(\bbs, \bbs'),
&\nonumber\\&
    & h(\tenbR,\tenbR')
    ~:=~&
    \frac{\gamma}{2} \sum_{\bbs} \left( \tenbR(\bbs) - \tenbR'(\bbs) \right)^2,
\nonumber}
for which we impose simplex constraints to ensure that the columns of the factors and the weights are valid probability distributions as described in Section~\ref{S:markov_tensor}.
\black{Note that $f$ is the negative log-likelihood of the observed transition pairs $(\bbs_{n-1},\bbs_n)$ treated as independent draws from $\tenbQ$, rather than the exact likelihood of $\ccalX$.}
\black{By stationarity, summing $\tenbQ(\bbs,\bbs')$ over either $\bbs'$ or $\bbs$ yields the same stationary tensor $\tenbR$}, hence our additional penalty $h$\black{, weighted by $\gamma\geq0$,} encouraging tensors $\tenbR$ and $\tenbR'$ to be similar, which are our stationary tensor estimates from either $\ccalQ$ or $\ccalQ'$.
The last constraint \black{bounds the entries of the weights and factors within $[\alpha,\beta]\subseteq[0,1]$, which is needed for the guarantees below, although in practice one may set $\beta=1$}.
However, for our proposed algorithm, \black{we require} $\alpha>0$ to prevent division by zero, but $\alpha$ can be arbitrarily small.

\black{If the true probability tensor $\tenbQtr$ were known, a more natural objective than the empirical negative log-likelihood of $\ccalX$ introduced in~\eqref{eq::negll} would be the KL divergence.
\alna{
&\nonumber\\[-0.7cm]&
    \kl(\tenbQtr,\tenbQ)
    &~:=~&
    \mbE_{\black{(\bbs,\bbs') \sim \tenbQtr}}\left[
        \log(\tenbQtr(\bbs,\black{\bbs')})
        -\log(\tenbQ(\bbs,\black{\bbs')})
    \right].
&\nonumber\\[-0.7cm]&
\nonumber}
However, estimating $\htenbQ$ by minimizing the negative log-likelihood of $\ccalX$ amounts to minimizing the empirical KL divergence $\klemp(\tenbQtr,\htenbQ)$ between $\tenbQtr$ and the estimate $\htenbQ$, in which the expectation over $\tenbQtr$ is replaced by the empirical frequencies $\ttenbQ$~\citep{yeredor2019maximum}, since
\alna{
&\nonumber\\[-0.7cm]&
    \klemp( \tenbQtr,\tenbQ )
    ~:=~
    \sum_{\bbs, \bbs'} \ttenbQ(\bbs, \bbs') \log \frac{\tenbQtr(\bbs, \bbs')}{\tenbQ(\bbs, \bbs')}
    ~=~
    f(\tenbQ) + \sum_{\bbs, \bbs'} \ttenbQ(\bbs, \bbs') \log \tenbQtr(\bbs, \bbs'),
&\nonumber\\[-0.7cm]&
\nonumber}
where the last term does not depend on $\tenbQ$.
Therefore, since $\klemp(\tenbQtr,\tenbQ)$ approximates the true KL divergence $\kl(\tenbQtr,\tenbQ)$, $f(\tenbQ)$ provides a surrogate objective for minimizing the true KL divergence.}
We next provide probabilistic guarantees for approximating the true $\tenbQtr$ with respect to the KL divergence when solving~\eqref{eq::negll}.
As we are interested in likelihood maximization, we let $\gamma = 0$ for the following analysis.
We assume $I_d = I_0$ for all $d \in [D]$ for simplicity, but our results can be easily extended to arbitrary dimensions.
We also impose the following assumptions.
\begin{myassumption}\label{assump:Q_conditions}
    We have that the following holds:
    \begin{itemize}[ left=30pt .. 40pt, noitemsep]
        \black{\item[\textbf{\textup{AS1}}] The true $\tenbQtr$ can be decomposed as $\tenbQtr = \llbracket \bblambdatr, \ccalQtr, \ccalQptr \rrbracket$ such that $\tenbQtr$ is a feasible solution of~\eqref{eq::negll}.
        }
        \item[\textbf{\textup{AS2}}] The tensor rank of $\tenbQtr$ is at most $K$.
        \black{\item[\textbf{\textup{AS3}}] The probabilities collected in $\tenbQtr$ and $\tenbRtr$ are bounded, that is, $\tenbQtr(\bbs,\bbs') \in [\Qmin/I_0, \Qmax/I_0]$ and $\tenbRtr(\bbs) \in [\Rmin,\Rmax]$ for every $\bbs,\bbs'\in\ccalS$.}
    \end{itemize}
\end{myassumption}
\black{Note that \textbf{AS2} is implied by \textbf{AS1}; we state it explicitly for clarity.}
\black{Observe that $\tenbQtr$ being a feasible solution of~\eqref{eq::negll} \black{with $\alpha>0$} implies that $\tenbQtr(\bbs,\bbs'), \tenbRtr(\bbs), \tenbPtr(\bbs,\bbs') > 0$ for all $\bbs,\bbs' \in \ccalS$, which corresponds to the minorization condition in~\citep{zhu2022learning}.
\black{This condition, which ensures that the chain mixes fast enough for the true distribution to be approximated arbitrarily well with sufficiently many samples, is what allows us to obtain probabilistic error bounds.}}
\black{More precisely, \textbf{AS3} yields $\tenbPtr(\bbs,\bbs') = \tenbQtr(\bbs,\bbs')/\tenbRtr(\bbs) \geq \Qmin/(I_0\Rmax)$ for all $\bbs,\bbs'\in\ccalS$, so that the chain satisfies the minorization condition $\tenbPtr(\bbs,\cdot) \geq \theta\,\ccalU(\cdot)$ for every $\bbs\in\ccalS$, where $\ccalU$ denotes the uniform distribution on $\ccalS$ and $\theta := I\Qmin/(I_0\Rmax) \in (0,1]$, with $\theta\leq 1$ since each row of $\tenbPtr$ sums to one.
The constant $\theta$ can be interpreted as a probability with which the chain forgets its current state at every step, in which case the next state is drawn from $\ccalU$ regardless of the current one.
Moreover, the minorization condition implies that the chain has a spectral gap with $1-\rho_+ \geq \theta$~\citep{zhu2022learning}, so $\theta$ also quantifies how fast the chain mixes.
The error bounds below depend explicitly on $\theta$.}
\black{Note that since \textbf{AS3} imposes no constraints on $\Qmax, \Qmin$ and $\Rmax,\Rmin$, it merely defines these constants, which are guaranteed to exist as a result of \textbf{AS1}.}
\black{These likelihood bounds in \textbf{AS3} are typical for concentration analyses~\citep{hao2018learning} and based on those in~\citep{zhu2022learning}.}
\black{Additionally, observe} that our bounds for entries of $\tenbQtr$ are scaled by $I_0$, but this is not so for $\tenbRtr$.
This is analogous to the setting in~\citep{zhu2022learning} that scales bounds of entries in $\tenbPtr$ by $I$, as entries of $\tenbPtr$ are conditional probabilities defined by dividing elements of $\tenbQtr$ by elements of $\tenbRtr$. 
Moreover, if we let $KI_0 \alpha^{2D+1} = \Qmin$ and $KI_0\beta^{2D+1} = \Qmax$, then any estimate from our optimization problem~\eqref{eq::negll} will have entries in $[\Qmin/I_0,\Qmax/I_0]$.
The following result characterizes how well we can estimate $\tenbQtr$ from an observed sequence $\ccalX$, based on a similar result for low-rank matrices in~\citep{zhu2022learning}.


\begin{theorem}\label{thm:Q_error}
    Consider $\htenbQ = \llbracket \hblambda, \hat{\ccalQ}, \hat{\ccalQ}' \rrbracket$ as the solution to~\eqref{eq::negll} with $\alpha,\beta$ such that $KI_0 \alpha^{2D+1} = \Qmin$ and $KI_0\beta^{2D+1} = \Qmax$.
    Under Assumption~\ref{assump:Q_conditions}, if the length $N \black{\,\geq 3}$ of $\ccalX$ satisfies \black{$\theta N\Rmax \geq 6\log N\max(3\log I , \log N)$}, then there exist universal constants $C_1,C_2>0$ such that for any $\xi > 1$,
    \alna{
    &\nonumber\\[-0.6cm]&
        \mbP\left[
            \kl(\tenbQtr,\htenbQ)
            \leq
            \max\left(
                \frac{ C_1 \Qmax^2 \mu\, \black{\log N} }{ \black{\theta^5} \Qmin^3 N },
                \frac{ \xi^2 }{ \mu }
            \right)
        \right]
        \geq\,
        1-
        C_2 e^{-\xi},
    &\label{eq:Q_error_kl}\\[-0.6cm]&
    \nonumber}
    where $\mu := K D I_0 \log I_0 \Rmax$.
\end{theorem}

The proof of Theorem~\ref{thm:Q_error} can be found in Appendix~\ref{app:thm2_proof}.
\black{Note that Theorem~\ref{thm:Q_error} characterizes the statistical error of a global minimizer of~\eqref{eq::negll}, as is common for nonconvex estimators~\citep{zhu2022learning}, whereas the algorithm in Section~\ref{Ss:algo} is guaranteed to converge to a stationary point. Bounding the error of the returned estimate would require an additional optimization error term, which we leave for future work.}
\black{The first term in~\eqref{eq:Q_error_kl} decreases with the number of samples $N$ and, since $\mu$ grows with $K$, $D$, and $I_0$, it also decreases for a lower rank $K$ or a smaller state space, as would be expected.
The second term does not depend on $N$ and decreases with $\mu$. It arises from the uniform concentration argument in Lemma~\ref{lem:dkl_approx}, as in~\citep{zhu2022learning}.
Hence, a larger $N$ never worsens the bound, and it strictly improves it while the first term dominates, that is, while $N/\log N \leq C_1\Qmax^2\mu^2/(\xi^2\theta^5\Qmin^3)$, after which the bound saturates at $\xi^2/\mu$.
This saturation is also present in the error bounds of~\citep{zhu2022learning} for low-rank matrices, where it is likewise attributed to the uniform concentration of the empirical KL divergence, and where it is removed through an alternative proof strategy at the cost of a worse dependence on the entrywise bounds of the transition matrix.
In contrast, since decreasing $K$, $D$, or $I_0$ also increases the second term, the improvements with respect to these parameters only hold when the first term dominates.}
We also identify settings in which estimating $\tenbQtr$ is more challenging.
Observe that the error bound increases with rarer transitions (small $\Qmin$) or more complex dynamics (large $\Qmax/\Qmin$).
\black{The factor $\theta^{-5}\log N$ further captures the memory of the chain through its minorization constant, so that the bound degrades for chains that forget their current state slowly. This dependence is conservative, as it arises from worst-case bounds on the regeneration times of the chain and from the blocking argument that handles the dependence between consecutive transitions. In particular, when the transition probabilities are close to uniform, for which $\theta \approx 1$, it reduces to a logarithmic factor in $N$.}
Conversely, the bound decreases if states are closer to occurring uniformly at random, that is, for smaller $\Rmax \geq 1/I$.
\black{Indeed, a low $\Rmax$ increases our likelihood of observing more diverse state transitions in a given trajectory, so that fewer samples $N$ are needed for a given accuracy.}
\black{Moreover, by minimizing the KL divergence to estimate the {\it joint} probabilities $\tenbQtr$ rather than the {\it transition} probabilities in $\tenbPtr$, as is more common for Markov chain estimation~\citep{li2018estimation, zhu2022learning}, the error rate in~\eqref{eq:Q_error_kl} depends on $\Rmax \leq 1$, whereas the rate in~\citep{zhu2022learning} depends on $\Rmax/\Rmin \geq 1$.
Note, however, that the two rates bound the KL divergence between different objects, namely the joint and the transition probabilities, so this comparison should be interpreted with care.}
Thus, we observe that Markov chain estimation depends on available data, problem difficulty, and tensor structure, where a low-rank tensor is naturally more advantageous.
By the marginalization of $\tenbQtr$ in~\eqref{eq:R_cpd}, we also bound the recovery error of $\tenbRtr$.

\begin{corollary}\label{cor:R_error}
    Under the same conditions as Theorem~\ref{thm:Q_error}, \black{and with $\Rmin \leq K\alpha^{D+1}$, which can always be assumed since \textbf{AS3} merely defines $\Rmin$ as a lower bound on the entries of $\tenbRtr$,} there exist universal constants $C_1,C_2>0$ such that for any $\xi > 1$,
    \alna{
    &\nonumber\\[-0.6cm]&
        \mbP\!\left[
            \kl(\tenbRtr,\htenbR)
            \leq
            \frac{2 I \Qmax^2 \Rmax}{ I_0 \Qmin \Rmin^2 }
            \max\!\left(
                \frac{ C_1 \Qmax^2 \mu\, \black{\log N} }{ \black{\theta^5} \Qmin^3 N },
                \frac{ \xi^2 }{ \mu }
            \right)
        \right]
        \!\geq
        1 -
        C_2 e^{-\xi},
    &\nonumber\\[-0.2cm]&
    &\label{eq:R_error_kl}\\[-0.7cm]&
    \nonumber}
    where $\mu := K D I_0 \log I_0 \Rmax$\black{, and $\htenbR := \llbracket \hblambda, \hat{\ccalQ} \rrbracket$ denotes the stationary tensor obtained by marginalizing $\htenbQ$ over the next state}.
\end{corollary}

Corollary~\ref{cor:R_error} is proven in Appendix~\ref{app:cor2_proof}.
Thus, estimating $\tenbRtr$ has a similar error rate as for $\tenbQtr$ even if the chain is not reversible, for which we may have $\rank(\tenbRtr) < K$, and $\llbracket \bblambdatr,\ccalQtr \rrbracket = \llbracket \bblambdatr,\ccalQptr \rrbracket$ may not be the unique CPD of $\tenbRtr$.
Note that the KL divergence error rates in~\eqref{eq:Q_error_kl} and~\eqref{eq:R_error_kl} are easily adapted for the Frobenius error as in~\citep{zhu2022learning} using~\eqref{eq:Q_kl_frob_bound} and~\eqref{eq:Q_R_frob_bound} in Appendix~\ref{app:cor2_proof}.
Theorem~\ref{thm:Q_error} and Corollary~\ref{cor:R_error} demonstrate the advantage of using the CPD of $\tenbQtr$ to recover Markov chains on multi-dimensional state spaces, which naturally depend on tensor structure via rank and state dimensions.

\subsection{Algorithm}\label{Ss:algo}

While the objective $\ccalL(\tenbQ, \tenbR, \tenbR')$ of~\eqref{eq::negll} is non-convex, fixing all but one of the variables in $\{ \bblambda \} \cup \ccalQ \cup \ccalQ'$ yields a convex constrained optimization problem in the remaining variable.
\black{This block-wise convexity is why alternating optimization is common for tensor decomposition, with many well-founded, efficient algorithms~\citep{fu2020computing}.}
We solve~\eqref{eq::negll} via block-randomized stochastic proximal gradient descent~\citep{fu2020block}, \black{originally proposed} for least squares (LS) CPD approximation.
This method is natural for recovering joint PMF tensors as it permits constraints and enjoys fast yet informative computations by sampling tensor \textit{fibers}, where we sample \textit{rows} of \black{the Khatri-Rao products of the factor matrices}.
Our adaptation of the algorithm in~\citep{fu2020block} requires modifications for estimating Markov chains, which we describe in further detail below.

We next provide the necessary derivations for applying our proposed Algorithm~\ref{alg:markovcpd}, termed MarkovCPD.
First, we present an estimate of $\nabla_{\bbQ_d}\ccalL$ for $d \in [D]$, which is defined analogously for $\nabla_{\bbQ'_d} \ccalL$.
This requires the $d$-mode matricization of $f$ and $h$ in~\eqref{eq::negll}, so we define 
\alna{
&\nonumber\\[-0.7cm]&
    \bbU_d := 
    \bigg( \bigodot_{c\neq d} \bbQ_c \bigg) 
    \bbLambda, 
    ~~
    \bbV_d := 
    \bigg(
        \bigg( \bigodot_{c\neq d} \bbQ_c \bigg)
        \odot 
        \bigg( \bigodot_{c=1}^D \bbQ'_c \bigg) 
    \bigg)
    \bbLambda
&\nonumber\\[-0.7cm]&
\nonumber}
for $\bbLambda = \diag(\bblambda)$, where we also define matrices $\bbU'_d$ and $\bbV'_d$ analogously for $\bbQ'_d$.
Observe that the above definitions correspond to $\mat_d(\tenbQ) = \bbV_d\bbQ_d^\top$, $\mat_{d+D}(\tenbQ) = \bbV'_d\bbQ_d^{\prime\top}$, \black{$\mat_d(\tenbR) = \bbU_d\bbQ_d^\top$, and $\mat_d(\tenbR') = \bbU'_d \bbQ_d^{\prime\top}$}.

To update $\bbQ_d$, we perform stochastic sampling, where we sample two random sets of $F$ $d$-mode fibers, which correspond to selecting rows from $\bbV_d$ and $\bbU_d$~\citep{fu2020block}.
In particular, let $\fibVd\in\{ 0,1 \}^{ I^2/I_d }$ and $\fibUd \in \{ 0,1 \}^{I/I_d}$ be indicator vectors determining the fibers sampled from $\bbV_d$ and $\bbU_d$, respectively, where $\bbone^\top \fibVd = \bbone^\top \fibUd = F$, and we set $F$ nonzero entries each of $\fibVd$ and of $\fibUd$ uniformly at random.
Note that we need not \black{use the same} $F$ for both $\fibVd$ and $\fibUd$.
With $\FibVd := \diag(\fibVd)$ and $\FibUd := \diag(\fibUd)$, our gradient estimate with respect to $\bbQ_d$ is
\alna{
&\nonumber\\[-0.7cm]&
    \bbG_d
    &~:=~&
    \frac{\gamma}{F}
    \big( 
        \bbQ_d \bbU_d^\top 
        -
        \bbQ'_d \bbU_d^{\prime\top} 
    \big) 
    \FibUd
    \bbU_d
    -
    \frac{1}{F}
    \bigg[
        \frac{ \mat_{d}(\ttenbQ) }{ \bbV_d\bbQ_d^\top }
    \bigg]^\top
    \!\!
    \FibVd
    \bbV_d,
&\nonumber\\[-0.2cm]&
&\label{eq:grad_q}\\[-0.7cm]&
\nonumber}
where the fraction in the second term corresponds to elementwise division between $\mat_d(\ttenbQ)$ and $\bbV_d\bbQ_d^\top$.
\black{Sampling these two sets is required to ensure that $\bbG_d$ is an unbiased estimate of the gradient of $\ccalL$ in~\eqref{eq::negll} with respect to $\bbQ_d$ up to a positive scaling and a rescaling $\gamma' = I\gamma$ of the penalty weight, that is, the expectation of $\bbG_d$ over sampling $\fibVd$ and $\fibUd$ uniformly at random is proportional to the gradient of \black{$f + I\,h$}. Since $\gamma$ is a tuning parameter, this rescaling can be absorbed into its choice, and with a slight abuse of notation we keep denoting the penalty weight by $\gamma$ and the objective by $\ccalL$. The formal derivation can be found in Appendix~\ref{app::thm_stationarity_proof}.} 
The gradient estimate $\bbG_d'$ with respect to $\bbQ'_d$ has an identical formulation to~\eqref{eq:grad_q} besides interchanging factors in $\ccalQ$ and $\ccalQ'$.

To approximate the gradient $\nabla_{\bblambda}\ccalL$, we define
\alna{
    \bbU := \bigodot_{c=1}^D \bbQ_c,
    \qquad
    \bbV := 
    \bigg(\bigodot_{c=1}^D \bbQ_c \bigg)
    \odot
    \bigg(\bigodot_{c=1}^D \bbQ'_c \bigg),
\nonumber}
with an analogous definition for $\bbU'$ such that $\vect(\tenbQ) = \bbV\bblambda$, $\vect(\tenbR) = \bbU\bblambda$, and $\vect(\tenbR') = \bbU'\bblambda$.
We also sample $F$ fibers by generating $\fibV \in \{ 0,1 \}^{I^2}$ and $\fibU \in \{0,1\}^{I}$, which select rows of $\bbV$ and $\bbU$, respectively.
For $\FibV:=\diag(\fibV)$ and $\FibU:=\diag(\fibU)$, our gradient estimate for $\bblambda$ is
\alna{
&\nonumber\\[-0.7cm]&
    \!\!\!
    \bbg
    \!
    :=
    \!
    \frac{\gamma}{F}
    (\bbU-\bbU')^{\!\top}
    \FibU
    (\bbU-\bbU')
    \bblambda
    -
    \frac{1}{F}
    \bbV^{\!\top }
    \FibV
    \!
    \Big[ \frac{ \vect(\ttenbQ) }{ \bbV\bblambda } \Big],
&\label{eq:grad_lambda}\\[-0.7cm]&
\nonumber}
where the second term again computes elementwise division between $\vect(\ttenbQ)$ and $\bbV\bblambda$ as in~\eqref{eq:grad_q}.
We also show in Appendix~\ref{app::thm_stationarity_proof} that $\bbg$ is \black{likewise} an unbiased estimate of the gradient $\nabla_{\bblambda} \ccalL$ \black{up to a positive scaling} under uniformly random sampling of fibers in $\fibV$ and $\fibU$.

\begin{algorithm}[t]
\caption{MarkovCPD}
\label{alg:markovcpd}
\SetKwInput{Input}{Input}
\SetKwInOut{Output}{Output}
    \Input{ 
        $\ttenbQ$, 
        $\gamma \geq 0$,
        $K$,
        \black{$F$, $\alpha$, $\beta$,}
        step sizes $\{\omega^{(k)}\}_{k\in\naturals}$. 
    }
    \SetAlgoLined
    Initialize $\bblambda^{(0)}$, $\ccalQ^{(0)}$, $\ccalQ^{\prime(0)}$, ~ $k=0$. \\
    \While{Stopping criteria not met}{
        Sample mode $m \in [2D+1]$ uniformly at random. \\
        \uIf{$m \leq D$}{
            Sample fibers $\fibVd \in\{0,1\}^{\frac{I^2}{I_d}}$, $\fibUd \in\{0,1\}^{\frac{I}{I_d}}$ and
            update $\bbQ_d^{(k)}$ for $d=m$ via~\eqref{eq:grad_q} and~\eqref{eq:prox_simp}:
            \alna{
                \bbQ_d^{(k+1)} = \ccalP_{\scriptscriptstyle \bbDelta}\big(\bbQ^{(k)}_d - \omega^{(k)} \bbG_d^{(k)} \big).
            \label{eq:mcpd_Qd_update}}
        }
        \uElseIf{$D < m \leq 2D$}{
            Sample fibers $\fibVd \in\{0,1\}^{\frac{I^2}{I_d}}$, $\fibUd \in\{0,1\}^{\frac{I}{I_d}}$ and
            update $\bbQ_d^{\prime(k)}$ for $d=m-D$ via~\eqref{eq:grad_q} and~\eqref{eq:prox_simp}:
            \alna{
                \bbQ_d^{\prime(k+1)} = \ccalP_{\scriptscriptstyle \bbDelta}\big(\bbQ^{\prime(k)}_d - \omega^{(k)} \bbG_d^{\prime(k)} \big).
            \label{eq:mcpd_Qprid_update}}
        }
        \ElseIf{$m>2D$}{
            Sample fibers $\fibV \in\{0,1\}^{I^2}$\!, $\fibU \in\{0,1\}^{I}$ and
            update $\bblambda^{(k)}$ via~\eqref{eq:grad_lambda} and~\eqref{eq:prox_simp}:
            \alna{
                \bblambda^{(k+1)} = \ccalP_{\scriptscriptstyle \bbDelta}\!\big(\bblambda^{(k)} - \omega^{(k)}\bbg^{(k)} \big).
            \label{eq:mcpd_lambda_update}}
        }
        Update iteration: $k = k + 1$.
    }
    \Output{ $\llbracket \bblambda^{(k)}, \ccalQ^{(k)}, \ccalQ^{\prime(k)} \rrbracket$.}
\end{algorithm}

\begin{figure}[t]
    \centering
    \hspace{0.7cm}
    \begin{minipage}[b][][b]{.26\textwidth}
        \scalebox{1.}{\input{figs/fig1a_jmlr}}
    \end{minipage}
    \hfill\hspace{-1.2cm}
    \begin{minipage}[b][][b]{.26\textwidth}
        \scalebox{1.}{\input{figs/fig1b_jmlr}}
    \end{minipage}
    \hfill\hspace{-1.2cm}
    \begin{minipage}[b][][b]{.26\textwidth}
        \scalebox{1.}{\input{figs/fig1c_jmlr}}
    \end{minipage}
    \hspace{-0.4cm}
    \vspace{-.3cm}
    \caption{
    (a) 
    Error for estimated transition probability tensors $\htenbP$ as the observed trajectory length $N$ increases for synthetic, low-rank tensors $\tenbPtr$.
    (b)
    Error for estimated transition probability tensors $\htenbP$ as the size of the first dimension $I_1$ increases for synthetic, approximately block-diagonal tensors $\tenbPtr$.
    (c)
    Comparison of estimation error for \textbf{MarkovCPD} and low-rank matrix baselines as the number of parameters for each model increases.
    }
    \vspace{-.4cm}
\label{f:synth_exps}
\end{figure}
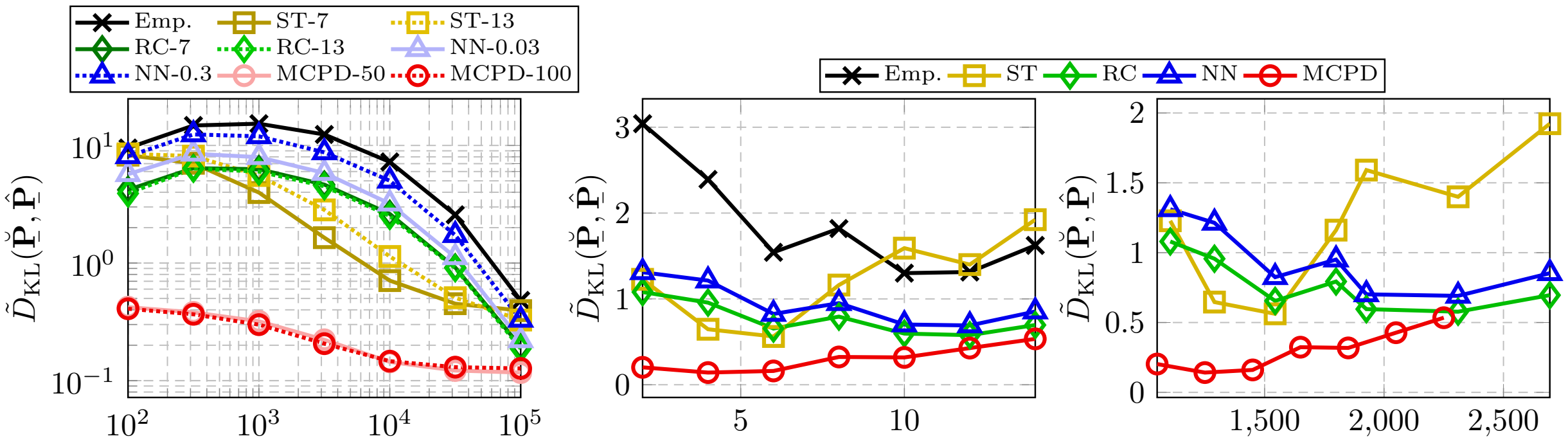
Due to our constraints in~\eqref{eq::negll}, we require a proximal operation.
More specifically, we perform gradient updates via~\eqref{eq:grad_q} and~\eqref{eq:grad_lambda}, which we also must project onto the feasible set in~\eqref{eq::negll}, that is, ensuring that $\bblambda$ and the columns of factors in $\ccalQ,\ccalQ'$ represent valid probability distributions.
We define the following projection for any matrix, including column vectors,
\alna{
    \ccalP_{\scriptscriptstyle \bbDelta}(\bbX)
    \,=
    &&
    \argmin_{\bbZ \in [\alpha,\beta]^{m\times n}}
    \| \bbZ-\bbX \|_F^2
    ~~
    {\rm s.t.}~~
    \bbZ^\top \bbone = \bbone, 
\label{eq:prox_simp}}
where $\bbDelta$ denotes the set of matrices whose columns are capped probability simplices with entries bounded between $\alpha$ and $\beta$, defined for the constraint in~\eqref{eq::negll}.
We apply~\eqref{eq:prox_simp} to gradient updates of $\bblambda$ or each column of $\bbQ_d$, $\bbQ_d'$ via~\citep{wang2015Projectioncappedsimplex}.
To see why~\eqref{eq:prox_simp} performs a proximal operation, note that the projection $\ccalP_{\scriptscriptstyle\bbDelta}$ restricted to a given matrix size is the proximal operator for an indicator function corresponding to the convex set of matrices with columns as bounded probability simplices.

With the above definitions, we present MarkovCPD in Algorithm~\ref{alg:markovcpd}.
In each iteration of MarkovCPD, we update either $\bblambda$ or one of the factor matrices using stochastic proximal gradient descent, which we select uniformly at random per iteration.
More specifically, we randomly select a mode $m\in[2D+1]$, where $m \leq D$ yields an update for factor matrix $d=m$ in $\ccalQ$, $D < m \leq 2D$ an update for factor matrix $d=m-D$ in $\ccalQ'$, and $m=2D+1$ an update for $\bblambda$.
The gradient updates for $\bbQ_d$ and $\bbQ_d'$ are computed as in~\eqref{eq:grad_q} and the gradient update for $\bblambda$ in~\eqref{eq:grad_lambda}.
We then perform column-wise projections via~\eqref{eq:prox_simp}, where we treat $\bblambda$ as a column vector, so columns of factors $\ccalQ,\ccalQ'$ and $\bblambda$ sum to 1 with entries contained in $[\alpha,\beta]$.

\subsection{Convergence analysis}\label{Ss:analysis}

While Algorithm~\ref{alg:markovcpd} is an adaptation of~\citep{fu2020block}, the algorithms are not exactly the same. 
In particular, our approach differs by including the latent factors $\bblambda$, minimizing the negative log-likelihood instead of the LS objective, and our introduction of the ergodic penalty $h$, which requires that we sample two sets of fibers, $\fibVd,\fibUd$ or $\fibV,\fibU$. 
Nevertheless, MarkovCPD still enjoys guaranteed convergence through a similar approach as in~\citep{fu2020block}.
\black{To state these assumptions, for a mode $m\in[2D+1]$ selected at iteration $k$ of Algorithm~\ref{alg:markovcpd}, let $\bbS_m^{(k)} \in \{ \bbQ_d^{(k)}, \bbQ_d^{\prime(k)}, \bblambda^{(k)} \}$ denote the updated block and $\bbG_m^{(k)} \in \{ \bbG_d^{(k)}, \bbG_d^{\prime(k)}, \bbg^{(k)} \}$ its gradient estimate 
\black{for $d=m$ if $m\leq D$ or $m=2D+1$ and $d = m-D$ if $D<m\leq 2D$, and let $\ccalL^{(k)} := \ccalL(\tenbQ^{(k)},\tenbR^{(k)},\tenbR^{\prime(k)})$.}
As shown in Appendix~\ref{app::thm_stationarity_proof}, $\mbE[\bbG_m^{(k)}] = c_m\nabla_{\bbS_m}\ccalL^{(k)}$, where $c_m := I_d/I^2$ \black{when $m \leq 2D$ and $c_m := 1/I^2$ when $m=2D+1$.}
We then require the following two assumptions.}

\begin{myassumption}
\label{ass::stepsize}
    \black{The step sizes $\{ \omega^{(k)} \}_{k\geq 0}$ of Algorithm~\ref{alg:markovcpd} follow the Robbins-Monro rule}
    \alna{
        {\textstyle \sum_{k=0}^\infty} \omega^{(k)} = \infty, 
        \quad
        {\textstyle \sum_{k=0}^\infty} (\omega^{(k)})^2 < \infty.
    \label{eq:assump_alpha}}
\end{myassumption}

\begin{myassumption}
\label{ass::variance}
    \black{There exists a sequence $\{ \sigma^{(k)} \}_{k\geq 0}$ bounding the variance of the rescaled gradient estimates of Algorithm~\ref{alg:markovcpd}, that is, $\mbE[ \| c_m^{-1}\bbG_m^{(k)} - \nabla_{\bbS_m} \ccalL^{(k)} \|_F^2 ] \leq (\sigma^{(k)})^2$ for every $m\in[2D+1]$, such that}
    \alna{
        {\textstyle \sum_{k=0}^\infty} (\sigma^{(k)})^2 < \infty, 
        \quad
        {\textstyle \sum_{k=0}^\infty} \omega^{(k)} (\sigma^{(k)})^2 < \infty.
    \label{eq:assump_sigma}}
\end{myassumption}

\black{Assumptions~\ref{ass::stepsize} and~\ref{ass::variance} require} that the step sizes $\omega^{(k)}$ and variances $\sigma^{(k)}$ exhibit reasonable decaying behavior, which allow us to guarantee the convergence of MarkovCPD.

\begin{theorem}
    \label{thm::stationarity}
    Under \black{Assumptions~\ref{ass::stepsize} and~\ref{ass::variance}}, the MarkovCPD iterates $\{ \bblambda^{(k)}, \ccalQ^{(k)}, \ccalQ^{\prime(k)} \}_{k\geq 0}$ satisfy
    \alna{
        \liminf_{k \rightarrow \infty} 
        \mbE\Big[
            \Big\| 
            {\textstyle\frac{1}{\omega^{(k)}} }
            (\bbS_m^{(k)}  - \bbS_m^{(k+1)})
            \Big\|_F^2
        \Big] = 0
        \quad
        \forall m \in [2D+1],
    \nonumber}
    where $\bbS_m^{(k)} \in \{ \bbQ_d^{(k)}, \bbQ_d^{\prime(k)}, \bblambda^{(k)} \}$ based on mode $m$ at iteration $k$ of Algorithm~\ref{alg:markovcpd}.
\end{theorem}

Thus, as long as the step sizes $\{ \omega^{(k)} \}_{k\geq 0}$ and the variances of the \black{gradient estimates} $\{ \sigma^{(k)} \}_{k\geq 0}$ decay sufficiently, then \black{a subsequence of the MarkovCPD iterates converges in expectation to a stationary point of $\ccalL$ over the feasible set of~\eqref{eq::negll}.}
\black{Both \black{assumptions} are standard in stochastic optimization and are inherited from~\citep{fu2020block}. Condition~\eqref{eq:assump_alpha} can be enforced through the choice of $\{\omega^{(k)}\}_{k\geq0}$, whereas condition~\eqref{eq:assump_sigma} can be satisfied through variance-reduction techniques or by increasing the number of sampled fibers $F$ as $k$ grows~\citep{xu2015block, zhu2022learning}.}


\section{Simulations}\label{S:sim}

We next demonstrate solving our proposed problem~\eqref{eq::negll} to approximate multi-dimensional Markov chains.
We aim to recover a transition probability matrix $\bbPtr$ from a sampled trajectory $\ccalX$ through the following methods:
(i) \textbf{MCPD}: MarkovCPD in Algorithm~\ref{alg:markovcpd},
(ii) \textbf{NN}: matrix estimation with a nuclear-norm regularizer~\citep{zhu2022learning},
(iii) \textbf{RC}: a relaxation of rank-constrained matrix estimation via a concave regularizer~\citep{li2018estimation}, and
(iv) \textbf{ST}: matrix estimation by truncating singular values~\citep{zhang2019spectral}.
We matricize the \textbf{MCPD} estimate $\hat{\bbQ} = \mat(\hat{\tenbQ})$ to compare to these matrix-valued methods.
Note that \textbf{NN} and \textbf{RC} directly estimate the transition probability matrix $\bbPtr$, whereas \textbf{MCPD} and \textbf{ST} recover $\bbQtr$, from which we can approximate $\breve{\bbr}$ and then $\bbPtr$.
Thus, to use $\ccalX$ for each method, we compute the empirical joint probability tensor $\ttenbQ$ via~\eqref{eq:Q_emp} for \textbf{MCPD}, the matricization $\tbQ = \mat(\ttenbQ)$ for \textbf{ST}, and the empirical transition probability matrix $\tbP$ for \textbf{NN} and \textbf{RC}, where
\alna{
    \tbP(\bbs,\bbs')
    :=
    \frac{ \left| \left\{ n \in [N] \,|\, \bbs_{n-1}=\bbs, \, \bbs_n = \bbs' \right\} \right| }
    { \left| \left\{ n \in [N] \,|\, \bbs_{n-1} = \bbs \right\} \right| }
\label{eq:P_emp}}
for every $\bbs,\bbs'\in\ccalS$ such that $\bbs$ occurs at least once, otherwise, if \black{$\bbs_{n-1} \neq \bbs$} for all $n\in[N]$, then $\tbP(\bbs,\bbs') = I^{-1}$.
We let ``\textbf{MCPD}-$X$'' denote \textbf{MCPD} with tensor rank $X$, while ``\textbf{ST}-$X$'' and ``\textbf{RC}-$X$'' imply matrix rank $X$.
Similarly, ``\textbf{NN}-$c$'' represents \textbf{NN} with $c$ as the nuclear norm penalty weight.

\subsection{Varying trajectory length}
\label{Ss:samples}

We first demonstrate the sample efficiency of MarkovCPD by estimating Markov chains as the observed trajectory length $N$ grows.
\black{To this end, we generate six-way tensors $\tenbQtr$ of rank $K=50$, so that state dimensions are $D=3$ with $I_d = 5$ for all $d \in [D]$, and we simulate the corresponding Markov chain to obtain synthetic data $\ccalX$ of different increasing lengths $N$.
We estimate $\tenbPtr$ using \textbf{MCPD} with $K_{\rm \scriptscriptstyle T} \in \{50,100\}$ in~\eqref{eq::negll}, together with the corresponding baselines.}
For a fair comparison, the matrix rank for \textbf{ST} is chosen such that \textbf{MCPD} and \textbf{ST} have approximately the same number of parameters, that is, we let $K_{\rm\scriptscriptstyle M} \in \{7,13\}$ for \textbf{ST} and \textbf{RC}.
For \textbf{NN}, in addition to the nuclear norm penalty with weights \black{$c$} $\in \{0.0316,0.316\}$, we also truncate the singular values of $\hbP$ prior to projecting onto the set of valid transition probability matrices, retaining $K_{\rm \scriptscriptstyle M} = 13$ singular values.
However, this does not guarantee that $\rank(\hbQ) \leq K_{\rm \scriptscriptstyle M}$ for \textbf{NN} or \textbf{RC}.
Indeed, \textbf{NN} and \textbf{RC} both estimate $I\times I$ matrices with $I^2 = 5^6$ total parameters, rendering them inherently more expressive than \textbf{MCPD} with $(2J+1)K_{\rm\scriptscriptstyle T}$ and \textbf{ST} with $(2 I + 1) K_{\rm \scriptscriptstyle M}$, \black{where $J := \sum_{d=1}^D I_d$.}

Fig.~\ref{f:synth_exps}a shows the \black{empirical} KL divergence between the true transition probability matrix $\bbPtr = \mat(\tenbPtr)$ and the estimated $\hbP$ for each method as the number of samples in $\ccalX$ grows from $N=10^2$ to $N=10^5$.
We also plot the error for the empirical matrix $\tbP$, denoted \textbf{Emp.} in Fig.~\ref{f:synth_exps}a.
For all $N$, \textbf{MCPD} achieves a lower error than all baselines, particularly for lower $N$, as expected since $\bbQtr$ can be represented as a low-rank tensor.
Furthermore, by our choices of $K_{\rm\scriptscriptstyle T}$ and $K_{\rm\scriptscriptstyle M}$, \textbf{MCPD} is most economical, with $1,550$ and $3,100$ parameters for \textbf{MCPD}-$50$ and \textbf{MCPD}-$100$, respectively, lower than the $1,757$ and \black{$3,263$} of \textbf{ST}-$7$ and \textbf{ST}-$13$, respectively, and far lower than the $5^6$ parameters of \textbf{RC} and \textbf{NN}.
For a moderate number of samples, we also observe that the more efficient \textbf{ST} outperforms \textbf{RC} and \textbf{NN}.
Conversely, with enough data to fit the more expressive models, \textbf{RC} and \textbf{NN} achieve lower error \black{than \textbf{ST}} at very high values of $N$.
However, these still do not reach the error of the much simpler models estimated via \textbf{MCPD}, \black{consistent with the sample complexity guarantees of Theorem~\ref{thm:Q_error} for low-rank tensors}.

\subsection{Varying dimensionality}
\label{Ss:blocks}

In addition to sample efficiency, we also demonstrate the advantages of MarkovCPD for modeling multivariate dynamic behavior.
We compare Markov chain estimation methods as the size of dimension $d=1$ grows from $I_1=2$ to $I_1 = 14$ while fixing the remaining dimensions $I_2 = I_3 = 4$ and rank $K = \rank(\black{\tenbQtr}) = 50$.
To maintain sufficient data for estimation as the number of states $I$ grows, we sample trajectories of length $N = 10 I \log I$.
Furthermore, our synthetic Markov chains are generated so the matricized joint probability matrix $\bbQtr = \mat(\tenbQtr)$ is approximately block diagonal with $I_1$ as the number of blocks.
We then compare \textbf{MCPD} to the matrix-based methods, where we let $K_{\rm\scriptscriptstyle T} = 50$ and choose $K_{\rm\scriptscriptstyle M}$ so that \textbf{MCPD} and \textbf{ST} have similar numbers of parameters, that is, $K_{\rm\scriptscriptstyle T}(2J+1) \approx K_{\rm\scriptscriptstyle M}(2I+1)$.
As for \textbf{NN}, we choose \black{$c$} $\in  \{0.0316, 0.316\}$ via a grid search.

We compare the error for all methods in Fig.~\ref{f:synth_exps}b.
For $I_1 \leq 6$, the number of blocks in $\bbQtr$ is less than the matrix rank $K_{\rm\scriptscriptstyle M}$, so \textbf{ST} is able to outperform \textbf{RC} and \textbf{NN}, but for $I_1 > 6$ the error of \textbf{ST} increases significantly as the matrix rank $K_{\rm\scriptscriptstyle M}$ is not large enough to sufficiently model a block-diagonal $\bbQtr$ with $I_1$ blocks.
Moreover, \textbf{MCPD} with $50(2I_1 + 17)$ parameters consistently outperforms \textbf{RC} and \textbf{NN} with $ 256 I_1^2 $ parameters.
For a more explicit comparison based on model size, Fig.~\ref{f:synth_exps}c compares the error as a function of the parameters for each method.
Note that since \textbf{RC} and \textbf{NN} estimate low-rank $\hbP$, we approximate their effective complexity by plotting them with the same number of parameters as \textbf{ST} in Fig.~\ref{f:synth_exps}c, but the actual number of parameters of \textbf{RC} and \textbf{NN} is far larger.
Despite this, \textbf{MCPD} remains superior to the matrix baselines, demonstrating the gains from our approach estimating multivariate chains.

\subsection{NYC taxi trips}
\label{Ss:real}

\begin{figure}[t]
    \centering
    \sbox0{\scalebox{1.15}{\input{figs/fig2a_taxi}}}%
    \begin{minipage}[b]{\wd0}
        \usebox0\par\vspace{-.8\baselineskip}\mbox{}
    \end{minipage}
    \hspace{.1\textwidth}
    \begin{minipage}[b]{.3\textwidth}
        \centering
        \includegraphics[width=\textwidth]{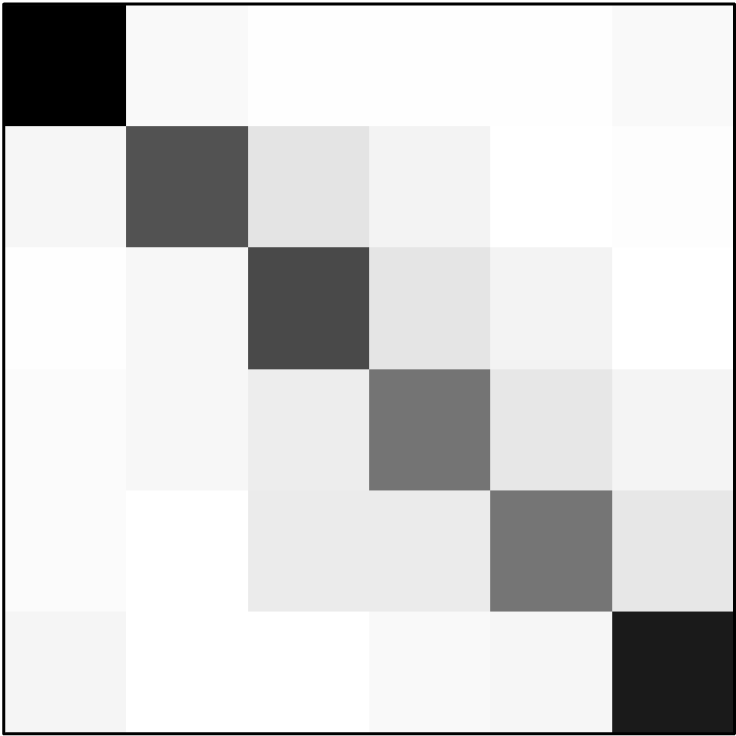}\\[.25cm]
        \small{(b) Time of day}
    \end{minipage}
    \caption{
    \black{(a)
    Error for estimated transition probability tensors $\htenbP$ as the observed trajectory length $N$ increases for NYC taxi trips.
    (b)
    Transition probability matrix $\hat{\bbP}^{(2)}$ corresponding to time of day for taxi stops in NYC.}
    }
\label{f:real_err}
\end{figure}

We next consider estimating route probabilities for taxi trips in Manhattan.
In particular, we observe taxi transitions from pickup to dropoff stops, where the $D=2$ state dimensions correspond to $I_1 = 66$ locations and time of day, represented by $I_2 = 6$ four-hour segments.
\black{The ground truth is the four-way tensor $\tenbPtr$, computed via~\eqref{eq:P_emp} from all 2.9 million taxi trips in January 2025, which we estimate from observed trajectories containing from $1\%$ to $10\%$ of all available trips.
Our goal is to predict $\tenbPtr$, and to this end, we compare \textbf{MCPD} for two ranks $K_{\rm \scriptscriptstyle T} \in \{ 20,40 \}$.}
As before, we let \black{$c$} $\in \{ 0.0316, 0.316 \}$ \black{for \textbf{NN}} and $K_{\rm \scriptscriptstyle M} \in \{ 4,8 \}$, again chosen to yield similar model sizes for \textbf{MCPD} and \textbf{ST}.

Estimation error for all methods is shown in Fig.~\ref{f:real_err}\black{a}, where we observe similar comparisons as in Fig.~\ref{f:synth_exps}a.
Both \textbf{MCPD}-$20$ and \textbf{MCPD}-$40$ rival or outperform all baselines as the observed trajectory lengths $N$ vary.
Since the ground truth $\bbPtr$ corresponds to an empirical estimate, the highly expressive \textbf{RC} attains a similar error to \textbf{MCPD}-$40$ for larger $N$, although \textbf{RC} requires far more parameters $I^2 = 156,816$ versus the $K_{\rm \scriptscriptstyle T}(2J+1) = 5,800$ of \textbf{MCPD}-$40$.
We also observe that \textbf{ST}-$8$ significantly outperforms \mbox{\textbf{ST}-$4$}, as expected since $\bbPtr$ is approximately block-diagonal with $I_2 = 6$ blocks.
Still, \textbf{ST}-$8$ maintains a higher error than \textbf{MCPD} for all $N$, demonstrating the value of \textbf{MCPD} for real-world multivariate Markov chains.

\begin{figure}[t]
    \centering
    \begin{minipage}[t]{.23\textwidth}
        \centering
        \includegraphics[width=\textwidth,trim=40bp 22bp 40bp 19bp,clip]{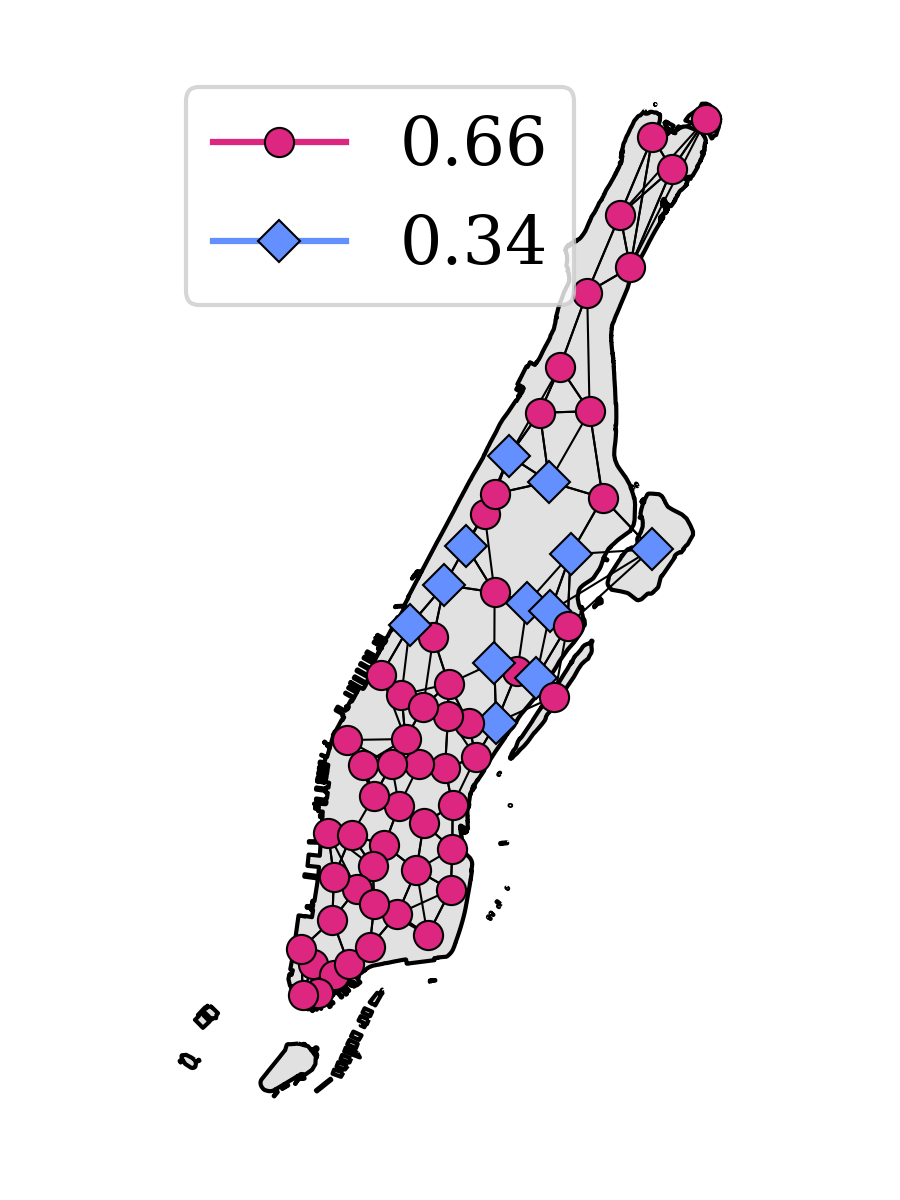}\\[.1cm]
        \small{(a) Pickup clusters}
    \end{minipage}
    \hspace{.005\textwidth}
    \begin{minipage}[t]{.23\textwidth}
        \centering
        \includegraphics[width=\textwidth,trim=40bp 22bp 40bp 19bp,clip]{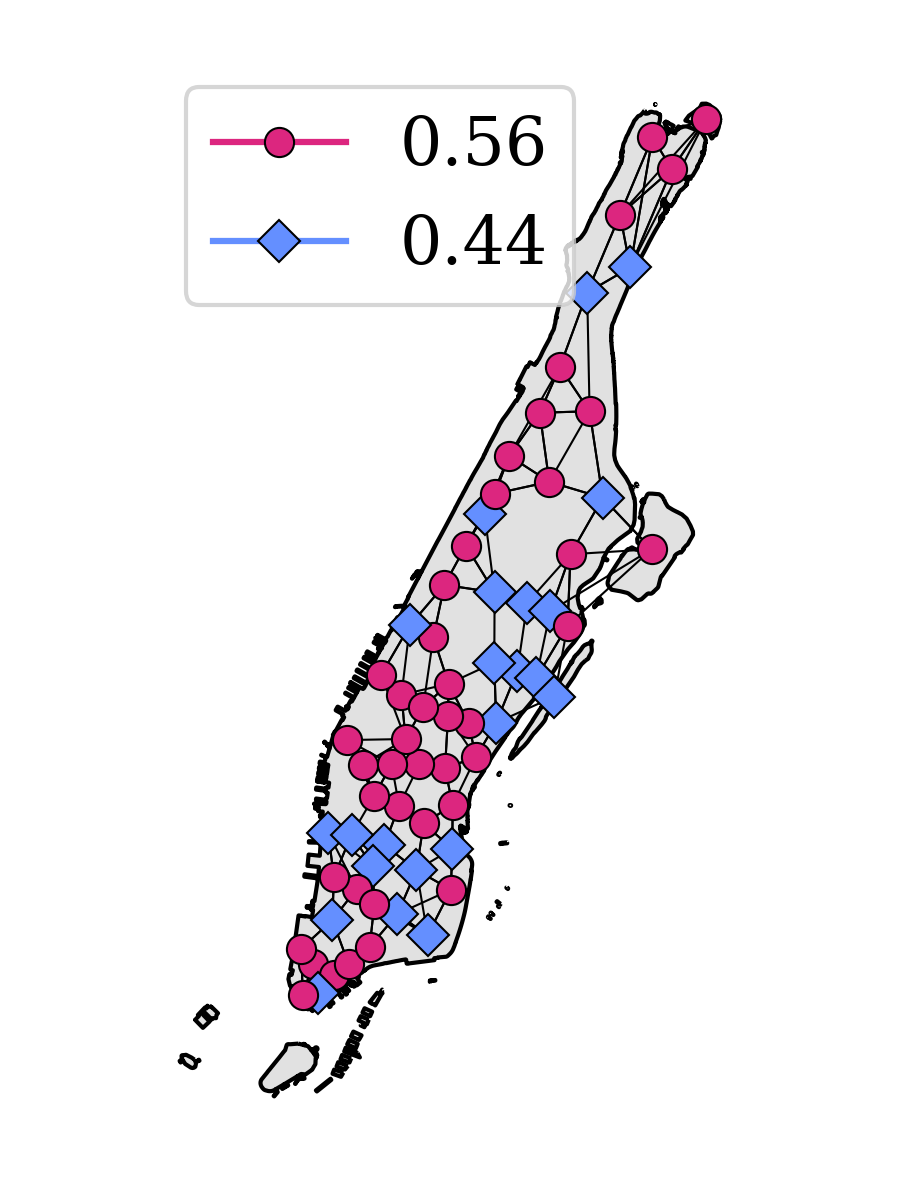}\\[.1cm]
        \small{(b) Dropoff clusters}
    \end{minipage}
    \hspace{.005\textwidth}
    \begin{minipage}[t]{.23\textwidth}
        \centering
        \includegraphics[width=\textwidth,trim=40bp 22bp 40bp 19bp,clip]{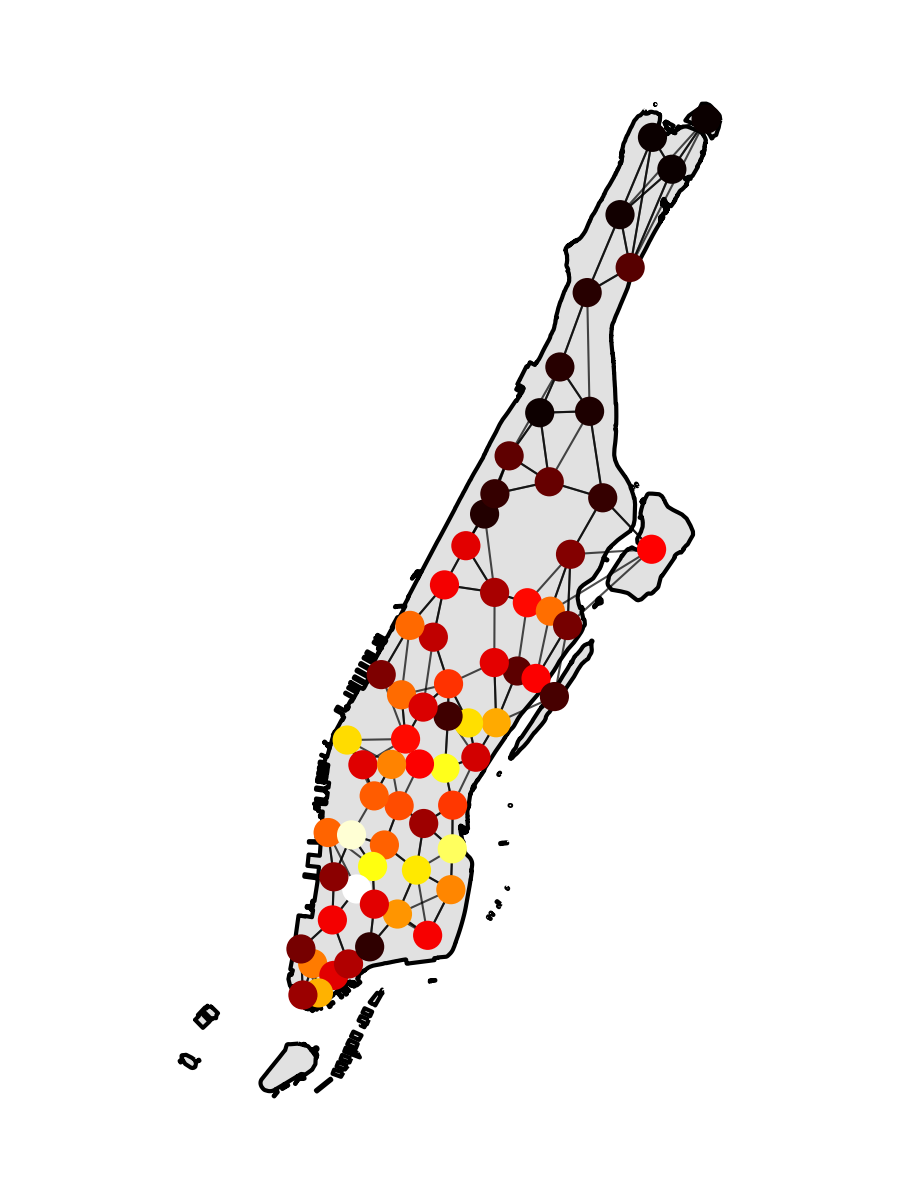}\\[.1cm]
        \small{(c) Pickup density\\(dropoff freq. $0.56$)}
    \end{minipage}
    \hspace{.005\textwidth}
    \begin{minipage}[t]{.23\textwidth}
        \centering
        \includegraphics[width=\textwidth,trim=40bp 22bp 40bp 19bp,clip]{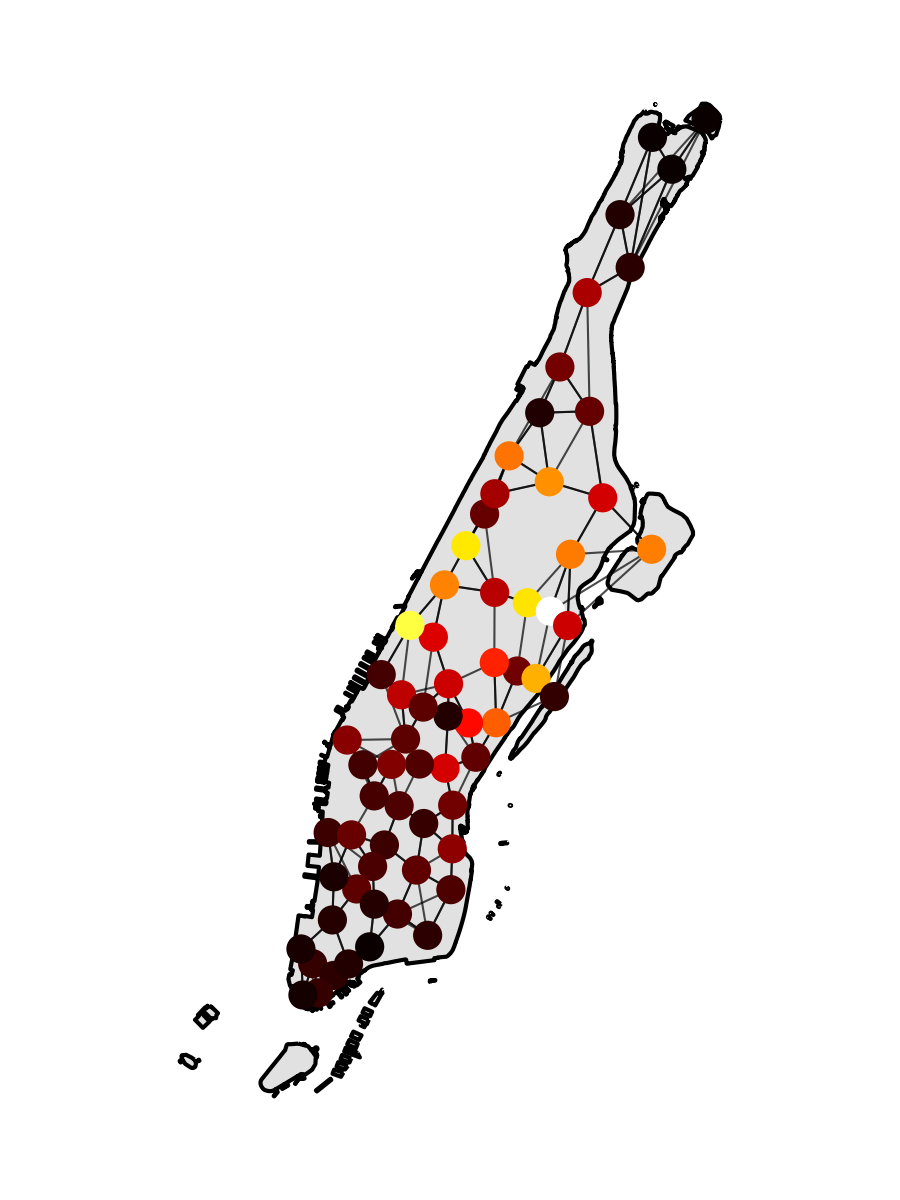}\\[.1cm]
        \small{(d) Pickup density\\(dropoff freq. $0.44$)}
    \end{minipage}
    \caption{
    \black{(a)}
    Taxi pickup locations in NYC clustered by factor matrix rows $\hat{\bbQ}_1$.
    Legend depicts frequencies of pickup stops for each cluster.
    \black{(b)}
    Taxi dropoff locations in NYC clustered by factor matrix rows $\hat{\bbQ}_1'$.
    Legend depicts frequencies of dropoff stops for each cluster.
    \black{(c)}
    Distribution of pickup locations for cluster of dropoff stops with frequency $0.56$.
    \black{(d)}
    Distribution of pickup locations for cluster of dropoff stops with frequency $0.44$.
    }
\label{f:real_vis}
\end{figure}

\black{Besides being more data-efficient, our tensor model enables insights that can be obtained by isolating individual dimensions for analysis.
To illustrate this, we next show how \textbf{MCPD}-$40$ allows us to explore the dynamical behavior of NYC taxi trips through the estimated $\hblambda$ and factor matrices $\hat{\ccalQ},\hat{\ccalQ}'$, where $\hat{\ccalQ} = \{ \hat{\bbQ}_1, \hat{\bbQ}_2 \}$ correspond to taxi pickup locations and times of day, with $\hat{\ccalQ}' = \{ \hat{\bbQ}_1', \hat{\bbQ}_2' \}$ defined analogously for taxi dropoff.}
We first consider the Markov chain corresponding to taxi stop time of day.
Fig.~\ref{f:real_err}\black{b} depicts the estimated transition probability matrix $\hat{\bbP}^{(2)} = \diag^{-1}(\hbr^{(2)})\hat{\bbQ}^{(2)}$, which we compute from $\hat{\bbQ}^{(2)} = \hat{\bbQ}_2 \hbLambda \hat{\bbQ}_2^{\prime\top}$ and $\hat{\bbr}^{(2)} = \hat{\bbQ}_2 \hblambda$ as described in Section~\ref{Ss:dimensions}.
The rows of $\hat{\bbP}^{(2)}$ correspond to the given time of day that a taxi picks up a passenger and the columns the time of day when the passenger is dropped off.
As expected, since taxi trips in NYC are short enough that they are unlikely to start and end within different four-hour segments, $\hat{\bbP}^{(2)}$ is predominantly diagonal.

We then consider dynamical behavior of taxi trips with respect to location.
Since the $i$-th row of the factor matrix $\hbQ_1$ (resp. $\hat{\bbQ}_1')$ denotes conditional likelihoods of a pickup (resp. dropoff) stop at the $i$-th location given $\hblambda$, we may view the factor matrices as describing the dynamical behavior of each location in Manhattan.
We thus apply $k$-means clustering to the rows of the factor matrices to identify locations with similar behavior.
More specifically, we visualize popular pickup stops in Fig.~\ref{f:real_vis}\black{a} by obtaining two clusters from $\hat{\bbQ}_1$, and we measure the ratio of the total pickup stops corresponding to each cluster.
We perform an analogous process on $\hat{\bbQ}_1'$ for dropoff stops in Fig.~\ref{f:real_vis}\black{b}, but we also plot the pickup stop distributions associated with the two clusters of dropoff regions in Figs.~\ref{f:real_vis}\black{c and d}, respectively.
We observe different regions of popularity in Figs.~\ref{f:real_vis}\black{a and b}, thus common pickup locations may differ from popular dropoff locations.
Indeed, Fig.~\ref{f:real_vis}\black{b} indicates that passengers are more likely to be dropped off at more remote regions of Manhattan, as well as near Times Square and the Financial District.
These more popular dropoff stops tend to be associated with pickups from Lower Manhattan according to Fig.~\ref{f:real_vis}\black{c}, while the less common dropoff locations correspond to pickups around Central Park\black{, as shown in Fig.~\ref{f:real_vis}d}.
Thus, MarkovCPD allows us to not only isolate behavior for each dimension, but, unlike for matrix methods, we also identify differences in dynamical behavior for transitions from versus to different states.

\section{Conclusion}\label{S:conc}

In this work, we proposed modeling multivariate Markov models via low-rank tensors.
We collected transition and joint probabilities for state pairs in tensors, and we leveraged the CPD of the joint probability tensor for a parsimonious model.
Most notably, we revealed that identifiability of the joint probability tensor can imply reversibility of the Markov chain.
We further estimated the CPD of the joint probability tensor through a maximum-likelihood optimization problem, which enjoys high-probability error bounds.
We solve this problem via MarkovCPD, our provably convergent block-randomized proximal gradient descent algorithm, which we illustrated in synthetic and real-world simulations.
In future work, we plan to explore other tensor decompositions, such as the Tucker decomposition, which allows us to consider more flexible latent factor sizes across state space dimensions.

\acks{
Preliminary results were presented at ICASSP 2025~\citep{navarro2025low}.}

\appendix

\black{
\section{Proof of Theorem~\ref{thm:tensor_matrix_rank}}\label{app:thm_tensor_matrix_rank_proof}

The first claim is straightforward. The classical Kruskal condition from~\cite[Theorem 3]{sidiropoulos2000uniqueness} applied to the $2D$ factor matrices of $\tenbQ$ implies that the CPD $\tenbQ=\llbracket\bblambda,\ccalQ,\ccalQ'\rrbracket$ is essentially unique.

We next prove the second claim. Since $\bbL=\bigodot_{d=1}^D\bbQ_d$, we have that
\alna{
&\nonumber\\[-0.7cm]&
    \rank(\bbL)
    \geq
    k_{\bbL}
    \geq
    \min\Bigg(
    {\textstyle\sum_{d=1}^D} k_{\bbQ_d}
    -
    D
    +
    1,
    K
    \Bigg)
    \geq
    K,
&\nonumber\\[-0.7cm]&
\nonumber}
where $k_{\bbL}$ denotes the Kruskal rank of $\bbL$. The second inequality follows from~\cite[Lemma 1]{sidiropoulos2000uniqueness}, and the last inequality follows from condition~\eqref{eq:Q_matrix_rank_cond}. Since $\bbL$ has $K$ columns, it follows that $\rank(\bbL)=K$. Applying the same argument to $\bbL'=\bigodot_{d=1}^D\bbQ'_d$ yields $\rank(\bbL')=K$.

Moreover, since $\rank(\tenbQ)=K$, all entries of $\bblambda$ are nonzero and thus $\bbLambda=\diag(\bblambda)$ is invertible. Therefore, using~\eqref{eq:Q_matrix_factorization}, we have that
\alna{
    \rank(\bbQ)
    =
    \rank\left(
    \bbL\bbLambda\bbL'^\top
    \right)
    =
    K.
\label{eq:Q_matrix_rank_proof}}
Finally, since $\bbP=\diag(\bbr)^{-1}\bbQ$ and the stationary distribution of an ergodic Markov chain is strictly positive, $\diag(\bbr)$ is invertible. Hence,
\alna{
    \rank(\bbP)
    =
    \rank(\bbQ)
    =
    \rank(\tenbQ)
    =
    K.
&\nonumber\\[-0.4cm]&
\nonumber}
}

\section{Proof of Theorem~\ref{thm:reversibility}}\label{app:thm1_proof}

Without loss of generality, let $\sum_{d} k_{\bbQ_d} \geq \sum_{d} k_{\bbQ'_d}$.
Then, the generalization of Kruskal's uniqueness condition from~\cite[Theorem 3]{sidiropoulos2000uniqueness} implies that $\tenbR = \llbracket \bblambda, \ccalQ \rrbracket$ is identifiable for $D\geq 3$, $K\geq 2$.
\black{In particular, $\rank(\tenbR)=K$, since a decomposition of $\tenbR$ with fewer than $K$ terms could be completed with zero terms into a $K$-term decomposition, contradicting the essential uniqueness of $\llbracket \bblambda, \ccalQ \rrbracket$, whose terms are all nonzero.}
\black{Hence, the factor matrices of $\tenbR$ are unique up to a permutation of their columns. The assumption that the coefficients in $\bblambda$ are distinct eliminates this permutation ambiguity. Therefore, given that $\tenbR=\llbracket\bblambda,\ccalQ\rrbracket=\llbracket\bblambda,\ccalQ'\rrbracket$, we have $\ccalQ=\ccalQ'$ and, consequently, $k_{\bbQ_d}=k_{\bbQ'_d}$.}
Since this implies that $k_{\bbQ_d}+k_{\bbQ'_d} = 2 k_{\bbQ_d}$, we can rewrite condition~\eqref{eq:krusk_cond} multiplied by $2$ to yield
\alna{
&\nonumber\\[-0.6cm]&
    {\textstyle\sum_{d=1}^D}
    (k_{\bbQ_d} + k_{\bbQ'_d})
    \geq
    4K + 2D - 2
    \geq
    2K + 2D - 1,
&\nonumber\\[-0.6cm]&
\nonumber}
which, by the same Kruskal rank condition from~\cite{sidiropoulos2000uniqueness}, implies that $\tenbQ= \llbracket \bblambda, \ccalQ, \ccalQ' \rrbracket$ is identifiable with the same rank $K$ and factor matrices $\ccalQ = \ccalQ'$.
The Markov chain with joint probability tensor $\tenbQ$ is reversible, as we have that $\tenbQ = \llbracket \bblambda, \ccalQ, \ccalQ' \rrbracket = \llbracket \bblambda, \ccalQ', \ccalQ \rrbracket$.

\section{Proof of Theorem~\ref{thm:Q_error}}\label{app:thm2_proof}

Under the conditions in~\eqref{eq::negll}, we can define a set of feasible probability tensors
\alna{
&\nonumber\\[-0.7cm]&
    \ccalC \! := \!
    \bigg\{
        \tenbQ\in 
        \!
        {\textstyle
        \left[\frac{\Qmin}{I_0}, \frac{\Qmax}{I_0}\right]^{\ccalS \times \ccalS} 
        }
        \!\!
        :\!
        \rank(\tenbQ) \leq K, 
        \langle \tenbQ, \barbelow{\bbone} \rangle = 1
    \bigg\}.
&\label{eq:feasible}\\[-0.7cm]&
\nonumber}
\black{Note that $\htenbQ\in\ccalC$, since by the choice of $\alpha$ and $\beta$ its entries lie in $[\Qmin/I_0,\Qmax/I_0]$, and similarly $\tenbQtr\in\ccalC$ by \textbf{AS1}.
Since $\htenbQ$ minimizes~\eqref{eq::negll} and $\tenbQtr$ is a feasible solution of~\eqref{eq::negll} by \textbf{AS1}, we have that $f(\htenbQ) \leq f(\tenbQtr)$, and thus}
\alna{
    \klemp(\tenbQtr,\htenbQ)
    &=&
    \sum_{\bbs,\bbs'}
    \ttenbQ(\bbs,\bbs')
    \left(
        \log \tenbQtr(\bbs,\bbs')
        -
        \log \htenbQ(\bbs,\bbs')
    \right)
&\nonumber\\&
    &=&
    f(\htenbQ)
    -
    f(\tenbQtr)
    \leq 0.
\nonumber}
\black{Consequently,}
\alna{
    \kl(\tenbQtr,\htenbQ)
    ~\leq~
    \kl(\tenbQtr,\htenbQ)
    -
    \klemp(\tenbQtr,\htenbQ)
    ~\leq~
    \black{
    \big| \kl(\tenbQtr,\htenbQ)
    -
    \klemp(\tenbQtr,\htenbQ) \big|.
    }
\label{eq:thm_basic}}
\black{For any $\xi>1$, let $\eta = \xi^2/\mu$, which satisfies $\eta \geq 1/(4\mu)$, and let $\ccalE$ denote the event in Lemma~\ref{lem:dkl_approx}, which holds with probability at least $1-C_2e^{-\sqrt{\eta\mu}} = 1-C_2e^{-\xi}$.
On $\ccalE$, we distinguish two cases.
If $\kl(\tenbQtr,\htenbQ) < \eta$, then $\kl(\tenbQtr,\htenbQ) < \xi^2/\mu$.
Otherwise, $\htenbQ\in\ccalC(\eta)$, and combining~\eqref{eq:thm_basic} with Lemma~\ref{lem:dkl_approx} yields
\alna{
    \kl(\tenbQtr,\htenbQ)
    \leq
    \frac{1}{2}\kl(\tenbQtr,\htenbQ)
    +
    \frac{ C_1 \Qmax^2 \mu\, \log N }{ \theta^5 \Qmin^3 N },
    \quad
    \text{that is,}
    \quad
    \kl(\tenbQtr,\htenbQ)
    \leq
    \frac{ 2C_1 \Qmax^2 \mu\, \log N }{ \theta^5 \Qmin^3 N }.
\nonumber}
Therefore, on $\ccalE$, we have that
\alna{
    \kl(\tenbQtr,\htenbQ)
    \leq
    \max\left(
        \frac{ 2C_1 \Qmax^2 \mu\, \log N }{ \theta^5 \Qmin^3 N },
        \frac{ \xi^2 }{ \mu }
    \right),
\nonumber}
which yields~\eqref{eq:Q_error_kl} after redefining $C_1$.}

\section{Proof of Corollary~\ref{cor:R_error}}\label{app:cor2_proof}

Similar to the proof of~\cite[Lemma EC.1]{zhu2022learning}, by a first-order Taylor approximation with an explicit second-order remainder, for any $\bbs,\bbs'\in\ccalS$ with $\bbdelta=(\bbs,\bbs')$, there exist $\kappa(\bbdelta) \in [\Qmin/I_0, \Qmax/I_0]$ and \black{$\bar{r}(\bbs)$ between $\htenbR(\bbs)$ and $\tenbRtr(\bbs)$} such that
\alna{
    \log \htenbR(\bbs) - \log \tenbRtr(\bbs)
    =
    \frac{ \htenbR(\bbs) - \tenbRtr(\bbs) }{ \tenbRtr(\bbs) }
    -
    \frac{ ( \htenbR(\bbs) - \tenbRtr(\bbs) )^2 }{ 2\bar{r}(\bbs)^2 },
&\nonumber\\&
    \log \htenbQ(\bbdelta) - \log \tenbQtr(\bbdelta)
    =
    \frac{ \htenbQ(\bbdelta) - \tenbQtr(\bbdelta) }{ \tenbQtr(\bbdelta) }
    -
    \frac{ ( \htenbQ(\bbdelta) - \tenbQtr(\bbdelta) )^2 }{ 2\kappa(\bbdelta)^2 }.
\nonumber
}
\black{Since $\Rmin \leq K\alpha^{D+1}$ and every feasible $\htenbR = \llbracket \hblambda, \hat{\ccalQ} \rrbracket$ satisfies $\htenbR(\bbs) \geq K\alpha^{D+1}$, we have that $\bar{r}(\bbs) \geq \Rmin$ for every $\bbs\in\ccalS$.}
Then, we obtain
\alna{
    \kl(\tenbRtr, \htenbR)
    &\,=\,&
    \sum_{\bbs}
    \big(\tenbRtr(\bbs)-\htenbR(\bbs)\big)
    +
    \sum_{\bbs}
    \frac{ \tenbRtr(\bbs) (\htenbR(\bbs) - \tenbRtr(\bbs))^2 }{ 2\bar{r}(\bbs)^2 }
&\nonumber\\&
    &\,=\,&
    \sum_{\bbs}
    \frac{ \tenbRtr(\bbs) (\htenbR(\bbs) - \tenbRtr(\bbs))^2 }{ 2\bar{r}(\bbs)^2 }
    ~\leq~
    \frac{ \Rmax }{ 2\Rmin^2 } \| \tenbRtr - \htenbR \|_F^2
    ~\leq~
    \frac{ \Rmax }{ \Rmin^2 } \| \tenbRtr - \htenbR \|_F^2,
\nonumber}
\black{where the first sum vanishes since both $\tenbRtr$ and $\htenbR$ sum to one,}
and we apply analogous steps to obtain 
\alna{
    \kl(\tenbQtr, \htenbQ)
    ~\geq~
    \frac{ \Qmin I_0 }{ 2 \Qmax^2 }
    \| \tenbQtr - \htenbQ \|_F^2.
\label{eq:Q_kl_frob_bound}}
We may then consider the fact that
\alna{
    \| \tenbQtr - \htenbQ \|_F^2 
    &~\geq~&
    \frac{1}{I}
    {\textstyle \sum_{\bbs}}
    \Big( {\textstyle \sum_{\bbs'}} \big(\tenbQtr(\bbs,\bbs') - \htenbQ(\bbs,\bbs') \big) 
    \!\Big)^2
&\nonumber\\&
    &~=~&
    \frac{1}{I}
    \| \tenbRtr - \htenbR \|_F^2,
&\nonumber\\[-0.15cm]&
\label{eq:Q_R_frob_bound}}
which yields the bound for $\tenbRtr$ in~\eqref{eq:R_error_kl} since
\alna{
    \kl(\tenbRtr, \htenbR)
    \leq
    \frac{ 2 I \Qmax^2 \Rmax }{ I_0 \Qmin \Rmin^2 } 
    \kl(\tenbQtr, \htenbQ).
\nonumber}

\section{Auxiliary results}\label{app:aux}

\begin{lemma}\label{lem:bound_expgamma}
    For any $\eta \geq 1/(4\mu)$ with $\mu$ defined in Theorem~\ref{thm:Q_error} and $\ccalC$ in~\eqref{eq:feasible}, \black{and $N\geq 3$ satisfying $\theta N\Rmax \geq 6\log N\max(3\log I , \log N)$,} we let $\ccalC(\eta) := \{ \htenbQ \in \ccalC : \kl(\tenbQtr,\htenbQ) \geq \eta \}$.
    Then, for any $\ell \in \naturals$, consider the definitions
    \alna{
        \ccalC_{\ell}
        ~:=~
        \big\{
            \htenbQ \in \ccalC(\eta):~
            2^{\ell-1}\eta \leq \kl(\tenbQtr, \htenbQ) \leq 2^{\ell} \eta
        \big\},
    &\label{eq:C_ell}\\[-0.05cm]&
        \Gamma_{\ell} 
        ~:=~
        \sup_{\barbelow{\scriptstyle \hbQ} \in \ccalC_{\ell}} 
        \big| 
            \kl(\tenbQtr,\htenbQ) - \klemp(\tenbQtr,\htenbQ)
        \big|.
    \label{eq:gamma_ell}
    }
    For some constant $C'>0$, we have that
    \alna{
        \mbE[\Gamma_{\ell}]
        &~\leq~&
        C' 
        \sqrt{\frac{ 2^{\ell} \Qmax^2 \eta \mu\, \black{\log N} }{ \black{\theta} \Qmin^3 N }}.
    \label{eq:expgamma_bound}}
\end{lemma}

\begin{lemma}\label{lem:dkl_approx}
    For $\eta \geq 1/(4\mu)$ with $\mu$ defined in Theorem~\ref{thm:Q_error} and $\ccalC(\eta)$ in Lemma~\ref{lem:bound_expgamma}, if \black{$N\geq3$ and $\theta N\Rmax \geq 6\log N\max(3\log I , \log N)$}, then \black{there exist constants $C_1,C_2 > 0$ such that, with probability at least $1 - C_2 e^{-\sqrt{\eta \mu}}$,}
    \alna{
        \black{
        \big|
            \klemp(\tenbQtr,\tenbQ) -  \kl(\tenbQtr,\tenbQ)
        \big|
        \leq
        \frac{1}{2} \kl(\tenbQtr,\tenbQ)
        +
        \frac{C_1 \Qmax^2 \mu\, \log N }{ \theta^5 \Qmin^3 N }
        \qquad
        \forall\, \tenbQ\in\ccalC(\eta).
        }
    \label{eq:dkl_approx_bound}}
\end{lemma}


\section{Proof of Lemma~\ref{lem:bound_expgamma}}\label{app:lem1_proof}

For notational convenience, we introduce $\bbdelta_n := (\bbs_{n-1},\bbs_n)$ such that $\tenbQtr(\bbs_{n-1},\bbs_n) = \tenbQtr(\bbdelta_n)$ for all $n\in[N]$.
{\color{black}Since consecutive pairs $\bbdelta_n$ and $\bbdelta_{n+1}$ share the state $\bbs_n$, we cannot directly apply a symmetrization argument to the pairs.
Instead, we first split the trajectory into segments of consecutive pairs that are nearly independent, and we then symmetrize at the level of segments.
To this end, for every $\htenbQ\in\ccalC_\ell$ and $n\in[N]$, we define the centered log-likelihood ratio
\alna{
&\nonumber\\[-0.7cm]&
    \chi_{\htenbQ}(\bbdelta_n)
    ~:=~
    \log\frac{\tenbQtr(\bbdelta_n)}{\htenbQ(\bbdelta_n)}
    -
    \mbE\bigg[\log\frac{\tenbQtr(\bbdelta_n)}{\htenbQ(\bbdelta_n)}\bigg],
&\nonumber\\[-0.7cm]&
\nonumber}
so that $\Gamma_{\ell} = \sup_{\htenbQ\in\ccalC_\ell} \big| \frac{1}{N}\sum_{n=1}^N \chi_{\htenbQ}(\bbdelta_n) \big|$.
Letting $\Lambda_q := \log(\Qmax/\Qmin)$, we have that $|\chi_{\htenbQ}(\bbdelta_n)| \leq 2\Lambda_q$, since the entries of $\tenbQtr$ and $\htenbQ$ lie in $[\Qmin/I_0,\Qmax/I_0]$.
Moreover, since $\bbs_0 \sim \tenbRtr$, the sequence of pairs $\{\bbdelta_n\}_{n=1}^N$ is stationary, so any $b$ consecutive pairs are jointly distributed as $(\bbdelta_1,\dots,\bbdelta_b)$.

\black{Recall the minorization constant $\theta$ from Section~\ref{Ss:problem}, and let $b := \lceil 2\log N/\theta \rceil$ and $B := \lfloor N/(2b) \rfloor$.
Since $N\geq 3$, we have that $\log N \geq \theta$ and thus $b \leq 3\log N/\theta$, so our assumption on $N$ implies that $N\Rmax \geq 2b\max(3\log I, \log N)$, and in particular that $N \geq 4b$.}
We partition the first $2Bb$ pairs into $2B$ consecutive segments of length $b$, which we alternately assign to an odd group and an even group, that is, for every $j\in[B]$,
\alna{
&\nonumber\\[-0.7cm]&
    \ccalX_j^{\rm o}
    ~:=~
    \big( \bbdelta_{2(j-1)b+1}, \dots, \bbdelta_{(2j-1)b} \big),
    \qquad
    \ccalX_j^{\rm e}
    ~:=~
    \big( \bbdelta_{(2j-1)b+1}, \dots, \bbdelta_{2jb} \big).
&\nonumber\\[-0.7cm]&
\nonumber}
Thus, the segment $\ccalX_j^{\rm o}$ contains the pairs with indices $n = 2(j-1)b+1,\dots,(2j-1)b$, and the segment $\ccalX_j^{\rm e}$ contains the pairs with indices $n = (2j-1)b+1,\dots,2jb$.
Since $2Bb > N-2b$, at most $2b$ pairs are not contained in any segment, and thus, by the triangle inequality,
\alna{
&\nonumber\\[-0.7cm]&
    \mbE[\Gamma_{\ell}]
    &~\leq~&
    \mbE\Bigg[
        \sup_{\barbelow{\scriptstyle \hbQ} \in \ccalC_{\ell}}
        \bigg|
            \frac{1}{N}
            \sum_{j=1}^{B}
            \sum_{n=2(j-1)b+1}^{(2j-1)b}
            \chi_{\htenbQ}(\bbdelta_n)
        \bigg|
    \Bigg]
&\nonumber\\&
    &&
    +\,
    \mbE\Bigg[
        \sup_{\barbelow{\scriptstyle \hbQ} \in \ccalC_{\ell}}
        \bigg|
            \frac{1}{N}
            \sum_{j=1}^{B}
            \sum_{n=(2j-1)b+1}^{2jb}
            \chi_{\htenbQ}(\bbdelta_n)
        \bigg|
    \Bigg]
    +
    \frac{4\Lambda_q b}{N},
&\label{eq:blocking_split}\\[-0.7cm]&
\nonumber}
where the first two terms correspond to the odd and even segments, respectively, and the last term bounds the contribution of the remaining pairs.
We bound the first term, and the second term follows analogously.

We next couple the odd segments to independent segments.
For every $j\in[B]$, let $\{\bbs^\ast_{j,k}\}_{k=0}^b$ be independent trajectories of the chain with $\bbs^\ast_{j,0}\sim\tenbRtr$, and let $\ccalX_j^\ast := (\bbdelta^\ast_{j,1},\dots,\bbdelta^\ast_{j,b})$ with $\bbdelta^\ast_{j,k} := (\bbs^\ast_{j,k-1},\bbs^\ast_{j,k})$, so that each segment $\ccalX_j^\ast$ is distributed as $(\bbdelta_1,\dots,\bbdelta_b)$.
The pairs in $\ccalX_j^{\rm o}$ depend only on the states $\bbs_{2(j-1)b},\dots,\bbs_{(2j-1)b}$, so two consecutive odd segments $\ccalX_j^{\rm o}$ and $\ccalX_{j+1}^{\rm o}$ are separated by the $b$ transitions from $\bbs_{(2j-1)b}$ to $\bbs_{2jb}$, which are those of the even segment $\ccalX_j^{\rm e}$.
By the Markov property and stationarity, the $\beta$-mixing coefficient of the chain at lag $k$ is $\beta_{\rm mix}(k) = \mbE_{\bbs\sim\tenbRtr}\big[ \|\tenbPtr^k(\bbs,\cdot) - \tenbRtr\|_{\rm TV} \big]$, where $\tenbPtr^k$ denotes the $k$-step transition probabilities.
Since $\tenbPtr(\bbs,\cdot) \geq \theta\,\ccalU(\cdot)$ for every $\bbs\in\ccalS$, we have that $\|\tenbPtr^k(\bbs,\cdot) - \tenbRtr\|_{\rm TV} \leq (1-\theta)^k$ for every $\bbs\in\ccalS$~\cite[Theorem~8]{roberts2004general}, and thus $\beta_{\rm mix}(b) \leq (1-\theta)^b$.
Then, by~\cite[Corollary~2.7]{yu1994rates}, for any bounded measurable function $\Phi$ of the odd segments,
\alna{
&\nonumber\\[-0.7cm]&
    \Big|
        \mbE\big[ \Phi\big( \ccalX_1^{\rm o}, \dots, \ccalX_B^{\rm o} \big) \big]
        -
        \mbE\big[ \Phi\big( \ccalX_1^\ast, \dots, \ccalX_B^\ast \big) \big]
    \Big|
    ~\leq~
    (B-1)\,\beta_{\rm mix}(b)\,\sup|\Phi|.
&\nonumber\\[-0.7cm]&
\nonumber}
We apply this bound to $\Phi$ given by the supremum in the first term of~\eqref{eq:blocking_split}, which satisfies $\sup|\Phi| \leq 2\Lambda_q Bb/N \leq \Lambda_q$ since it averages $Bb \leq N/2$ terms bounded by $2\Lambda_q$.
Since $b \geq 2\log N/\theta$, we have that $(1-\theta)^b \leq e^{-\theta b} \leq N^{-2}$, and since $B \leq N$, the coupling error is at most $\Lambda_q/N$.
Therefore,
\alna{
&\nonumber\\[-0.7cm]&
    \mbE\Bigg[
        \sup_{\barbelow{\scriptstyle \hbQ} \in \ccalC_{\ell}}
        \bigg|
            \frac{1}{N}
            \sum_{j=1}^{B}
            \sum_{n=2(j-1)b+1}^{(2j-1)b}
            \chi_{\htenbQ}(\bbdelta_n)
        \bigg|
    \Bigg]
    ~\leq~
    \frac{1}{N}\,
    \mbE\Bigg[
        \sup_{\barbelow{\scriptstyle \hbQ} \in \ccalC_{\ell}}
        \bigg|
            \sum_{j=1}^B
            \sum_{k=1}^b
            \chi_{\htenbQ}(\bbdelta^\ast_{j,k})
        \bigg|
    \Bigg]
    +
    \frac{\Lambda_q}{N}.
&\nonumber\\[-0.7cm]&
\nonumber}

We exploit Rademacher average properties for a symmetrization argument at the level of segments.
Let $\{\epsilon_j\}_{j=1}^B$ be i.i.d.\ Rademacher random variables independent of $\{\ccalX_j^\ast\}_{j=1}^B$.
Since the segments $\{\ccalX_j^\ast\}_{j=1}^B$ are i.i.d., the standard symmetrization argument with one Rademacher variable $\epsilon_j$ per segment~\cite[Lemma~6.3]{ledoux2011probability} yields
\alna{
&\nonumber\\[-0.7cm]&
    \mbE\Bigg[
        \sup_{\barbelow{\scriptstyle \hbQ} \in \ccalC_{\ell}}
        \bigg|
            \sum_{j=1}^B
            \sum_{k=1}^b
            \chi_{\htenbQ}(\bbdelta^\ast_{j,k})
        \bigg|
    \Bigg]
    ~\leq~
    2\,
    \mbE\Bigg[
        \sup_{\barbelow{\scriptstyle \hbQ} \in \ccalC_{\ell}}
        \bigg|
            \sum_{j=1}^B
            \epsilon_j
            \sum_{k=1}^b
            \log\frac{\tenbQtr(\bbdelta^\ast_{j,k})}{\htenbQ(\bbdelta^\ast_{j,k})}
        \bigg|
    \Bigg].
&\nonumber\\[-0.7cm]&
\nonumber}
Note that the pairs within each segment $\ccalX_j^\ast$ remain dependent, but this is not required, since each segment is treated as a single observation and the Rademacher variable $\epsilon_j$ flips the sign of the whole segment.
The even segments $\ccalX_1^{\rm e},\dots,\ccalX_B^{\rm e}$ are also separated by $b$ transitions and are distributed as the odd segments, so the second term in~\eqref{eq:blocking_split} admits the same bound.
Combining both bounds with~\eqref{eq:blocking_split} and using $2\Lambda_q/N \leq 2\Lambda_q b/N$, we obtain
\alna{
&\nonumber\\[-0.7cm]&
    \mbE[\Gamma_{\ell}]
    ~\leq~
    \frac{4}{N}\,
    \mbE\Bigg[
        \sup_{\barbelow{\scriptstyle \hbQ} \in \ccalC_{\ell}}
        \bigg|
            \sum_{j=1}^B
            \epsilon_j
            \sum_{k=1}^b
            \log\frac{\tenbQtr(\bbdelta^\ast_{j,k})}{\htenbQ(\bbdelta^\ast_{j,k})}
        \bigg|
    \Bigg]
    +
    \frac{6\Lambda_q b}{N}.
&\label{eq:blocking_bound}\\[-0.7cm]&
\nonumber}

We then return from one Rademacher variable per segment to one per pair via a vector contraction argument.
We consider the contraction map $\phi_{j,k}(t) := \frac{\Qmin}{I_0} \big( \log ( \tenbQtr( \bbdelta^\ast_{j,k} ) + t ) - \log ( \tenbQtr( \bbdelta^\ast_{j,k} ) ) \big)$~\cite{zhu2022learning} for $t \geq \Qmin/I_0 - \tenbQtr(\bbdelta^\ast_{j,k})$, which we extend linearly with unit slope for smaller $t$.
Then, $\phi_{j,k}(0) = 0$ and $\phi_{j,k}$ is $1$-Lipschitz on $\reals$, since $|\phi_{j,k}'(t)| = \frac{\Qmin/I_0}{\tenbQtr(\bbdelta^\ast_{j,k})+t} \leq 1$ whenever $\tenbQtr(\bbdelta^\ast_{j,k})+t \geq \Qmin/I_0$.
Moreover, since the entries of $\htenbQ\in\ccalC_\ell$ are at least $\Qmin/I_0$, we have that $\log\frac{\tenbQtr(\bbdelta^\ast_{j,k})}{\htenbQ(\bbdelta^\ast_{j,k})} = -\frac{I_0}{\Qmin}\phi_{j,k}\big( \htenbQ(\bbdelta^\ast_{j,k}) - \tenbQtr(\bbdelta^\ast_{j,k}) \big)$.
For every $j\in[B]$, we define $\psi_j:\reals^b\to\reals$ as $\psi_j(\bbt) := \sum_{k=1}^b \phi_{j,k}(t_k)$ for $\bbt = [t_1,\dots,t_b]^\top$, which is $\sqrt{b}$-Lipschitz with respect to the Euclidean norm, since $|\psi_j(\bbt)-\psi_j(\bbt')| \leq \|\bbt-\bbt'\|_1 \leq \sqrt{b}\,\|\bbt-\bbt'\|_2$.
Letting $\bbt_j(\htenbQ) := \big[ \htenbQ(\bbdelta^\ast_{j,1}) - \tenbQtr(\bbdelta^\ast_{j,1}),\dots,\htenbQ(\bbdelta^\ast_{j,b}) - \tenbQtr(\bbdelta^\ast_{j,b}) \big]^\top$, the sum inside~\eqref{eq:blocking_bound} can then be written as $-\frac{I_0}{\Qmin}\sum_{j=1}^B \epsilon_j\,\psi_j\big( \bbt_j(\htenbQ) \big)$.
Conditionally on the segments $\{\ccalX_j^\ast\}_{j=1}^B$, the vector contraction inequality in~\cite[Corollary~4]{maurer2016vector} states that, for i.i.d.\ Rademacher random variables $\{\epsilon_{j,k}\}_{j\in[B],k\in[b]}$ independent of $\{\ccalX_j^\ast\}_{j=1}^B$,
\alna{
&\nonumber\\[-0.7cm]&
    \mbE_{\epsilon}\Bigg[
        \sup_{\barbelow{\scriptstyle \hbQ}}
        \sum_{j=1}^B
        \epsilon_j\,
        \psi_j\big( \bbt_j(\htenbQ) \big)
    \Bigg]
    ~\leq~
    \sqrt{2b}\;
    \mbE_{\epsilon}\Bigg[
        \sup_{\barbelow{\scriptstyle \hbQ}}
        \sum_{j=1}^B
        \sum_{k=1}^b
        \epsilon_{j,k}
        \Big( \htenbQ(\bbdelta^\ast_{j,k}) - \tenbQtr(\bbdelta^\ast_{j,k}) \Big)
    \Bigg],
&\nonumber\\[-0.7cm]&
\nonumber}
where the suprema are taken over the same set of tensors, which can be restricted to a countable dense subset since all quantities are continuous in $\htenbQ$.
To handle the absolute value in~\eqref{eq:blocking_bound}, we take the suprema over $\ccalC_\ell\cup\{\tenbQtr\}$, which can only increase the right-hand side of~\eqref{eq:blocking_bound}.
Since $\bbt_j(\tenbQtr) = \bbzero$ and $\psi_j(\bbzero) = 0$, the suprema of $\sum_j\epsilon_j\psi_j(\bbt_j(\htenbQ))$ and of $-\sum_j\epsilon_j\psi_j(\bbt_j(\htenbQ))$ are then nonnegative, and their sum upper bounds the supremum of the absolute value.
Applying the inequality above to both $\psi_j$ and $-\psi_j$, which are also $\sqrt{b}$-Lipschitz, and noting that the term corresponding to $\tenbQtr$ vanishes on the right-hand side, we obtain from~\eqref{eq:blocking_bound} that
\alna{
&\nonumber\\[-0.7cm]&
    \mbE[\Gamma_{\ell}]
    ~\leq~
    \frac{8\sqrt{2b}\,I_0}{\Qmin}\,
    \mbE\Bigg[
        \sup_{\barbelow{\scriptstyle \hbQ} \in \ccalC_{\ell}}
        \Bigg|
            \frac{1}{N}
            \sum_{j=1}^B
            \sum_{k=1}^b
            \epsilon_{j,k}
            \Big( \htenbQ(\bbdelta^\ast_{j,k}) - \tenbQtr(\bbdelta^\ast_{j,k}) \Big)
        \Bigg|
    \Bigg]
    +
    \frac{6\Lambda_q b}{N},
&\nonumber\\[-0.7cm]&
\nonumber}
where the Rademacher variables $\epsilon_{j,k}$ are independent of each other and of the data, one per pair.
The dependence between pairs within a segment is thus accounted for by the factor $\sqrt{b}$, which arises from the Lipschitz constant of $\psi_j$.}

Let $\tenbE_{\black{j,k}}$ be a one-hot tensor such that $\langle \tenbQtr, \tenbE_{\black{j,k}} \rangle = \tenbQtr(\bbdelta^{\black{\ast}}_{\black{j,k}})$ for every \black{$j\in[B]$ and $k\in[b]$}.
We can then write
\alna{
&\nonumber\\[-0.7cm]&
    \mbE[\Gamma_{\ell}]
    ~\leq~
    \black{\frac{8\sqrt{2b}\,I_0}{\Qmin}}
    \mbE \! \Bigg[
        \sup_{\barbelow{\scriptstyle \hbQ} \in \ccalC_{\ell}}
        \Bigg| \inner{
            \frac{1}{N} \black{\sum_{j=1}^B \sum_{k=1}^b}
            \epsilon_{\black{j,k}} \tenbE_{\black{j,k}},
            \htenbQ - \tenbQtr
        } \Bigg|
    \Bigg]
    \black{+ \frac{6\Lambda_q b}{N}}
&\nonumber\\&
    ~~
    \leq
    \black{\frac{8\sqrt{2b}\,I_0}{\Qmin}}
    \mbE \! \Bigg[
            \sup_{\barbelow{\scriptstyle \hbQ} \in \ccalC_{\ell}}
            \norm{ \frac{1}{N} \black{\sum_{j=1}^B \sum_{k=1}^b}
                \epsilon_{\black{j,k}} \mat(\tenbE_{\black{j,k}}) }_2
            \norm{ \mat\big( \htenbQ - \tenbQtr \big) }_*
    \Bigg]
    \black{+ \frac{6\Lambda_q b}{N}}
&\nonumber\\&
    ~~
    \leq
    \black{\frac{8\sqrt{2b}\,I_0}{\Qmin}}
    \mbE \! \Bigg[ \Bigg\|
            \frac{1}{N} \black{\sum_{j=1}^B \sum_{k=1}^b} \epsilon_{\black{j,k}} \mat(\tenbE_{\black{j,k}})
        \Bigg\|_2 \Bigg]
    \sup_{\barbelow{\scriptstyle \hbQ} \in \ccalC_{\ell}}
    \norm{
        \mat\big( \htenbQ - \tenbQtr \big)
    }_*
    \black{+ \frac{6\Lambda_q b}{N}}.
&\nonumber\\[-0.25cm]&
&\label{eq:expgamma_cs}\\[-0.7cm]&
\nonumber}
We obtain a bound for $\mbE[\Gamma_{\ell}]$ by bounding the spectral and nuclear norms in~\eqref{eq:expgamma_cs}.
Observe that since \black{$\rank(\htenbQ)\leq K$ and $\rank(\tenbQtr)\leq K$}, the tensor rank of $\htenbQ - \tenbQtr$ is at most $2K$.
Thus, $\mat(\htenbQ-\tenbQtr)$ multiplies two matrices of size $I\times 2K$ and $2K \times I$, yielding a matrix with rank at most $\min(2K,I)\leq 2K$.
This fact along with~\eqref{eq:Q_kl_frob_bound} and the definition of $\ccalC_{\ell}$ gives us
\alna{
&\nonumber\\[-0.7cm]&
    \!\!\!\!
    \big\| \mat(\htenbQ - \tenbQtr) \big\|_*
    \leq
    2\sqrt{K} \big\| \htenbQ - \tenbQtr \big\|_F
    \leq
    2\Qmax \sqrt{
         \frac{2^{\ell+1} K \eta }{ \Qmin I_0 } }.
&\nonumber\\[-0.7cm]&
\label{eq:nuc_bound}
}
Next, we bound the spectral norm in~\eqref{eq:expgamma_cs} via the matrix Freedman inequality~\cite[Corollary 1.3]{tropp2011freedmans},
which requires us to define the predictable quadratic variations $W_1,W_2$~\cite{tropp2011freedmans} and bound them.
To this end, for every \black{$j\in[B]$ and $k\in\{0,\dots,b\}$}, we let $\bbe_{\black{j,k}} \in \{ 0,1 \}^I$ be a one-hot vector with all zero entries except at the index \black{corresponding to the state $\bbs^\ast_{j,k}$}, which yields $\bbZ_{\black{j,k}} := \epsilon_{\black{j,k}} \mat(\tenbE_{\black{j,k}}) = \epsilon_{\black{j,k}} \bbe_{ \black{j,k-1} } \bbe_{ \black{j,k} }^\top$ \black{for $k\in[b]$}.
\black{Since the Rademacher variables $\epsilon_{j,k}$ are independent of the segments, the matrices $\bbZ_{j,k}$ are, conditionally on the segments $\{\ccalX_j^\ast\}_{j=1}^B$, independent with zero mean, and thus form a matrix martingale difference sequence with respect to the filtration generated by the segments and the Rademacher variables.}
We can then define $W_1,W_2$ as
\alna{
    \Bigg\|
        \black{\sum_{j=1}^B \sum_{k=1}^b} \mbE\big[\bbZ_{\black{j,k}}^\top \bbZ_{\black{j,k}} \,\big|\, \black{\{\ccalX_j^\ast\}_{j=1}^B}\big]
    \Bigg\|_2
    &=&
    \Bigg\|
        \black{\sum_{j=1}^B \sum_{k=1}^b}
        \bbe_{\black{j,k}} \bbe_{\black{j,k}}^\top
    \Bigg\|_2
&\nonumber\\&
    &=&
    \max_{\bbs'\in\ccalS} ~
    \black{\sum_{j=1}^B \sum_{k=1}^b}
    \black{\mbI\left\{ \bbs^\ast_{j,k} = \bbs' \right\}}
    =: W_1,
&\nonumber\\&
    \Bigg\|
        \black{\sum_{j=1}^B \sum_{k=1}^b} \mbE\big[ \bbZ_{\black{j,k}} \bbZ_{\black{j,k}}^\top \,\big|\, \black{\{\ccalX_j^\ast\}_{j=1}^B} \big]
    \Bigg\|_2
    &=&
    \Bigg\|
        \black{\sum_{j=1}^B \sum_{k=1}^b}
        \bbe_{\black{j,k-1}} \bbe_{\black{j,k-1}}^\top
    \Bigg\|_2
&\nonumber\\&
    &=&
    \max_{\bbs\in\ccalS} ~
    \black{\sum_{j=1}^B \sum_{k=1}^b}
    \mbI\left\{ \black{\bbs^\ast_{j,k-1}} = \bbs \right\}
    =: W_2.
\nonumber
}
Next, we obtain a high probability bound for $W_1$.
\black{For any $\bbs' \in \ccalS$ and $j\in[B]$, let $C_j(\bbs') := \sum_{k=1}^b \mbI\{ \bbs^\ast_{j,k} = \bbs' \} \in [0,b]$ denote the number of visits of the segment $\ccalX_j^\ast$ to $\bbs'$, so that $W_1 = \max_{\bbs'\in\ccalS}\sum_{j=1}^B C_j(\bbs')$.
The variables $\{C_j(\bbs')\}_{j=1}^B$ are independent, and by stationarity, $\mbE[C_j(\bbs')] = b\,\tenbRtr(\bbs')$ and
\alna{
&\nonumber\\[-0.7cm]&
    \mathrm{Var}\big[ C_j(\bbs') \big]
    ~\leq~
    \mbE\big[ C_j(\bbs')^2 \big]
    ~\leq~
    b\,\mbE\big[ C_j(\bbs') \big]
    ~\leq~
    b^2 \Rmax.
&\nonumber\\[-0.7cm]&
\nonumber
}
By Bernstein's inequality for independent bounded random variables~\cite[Theorem~2.9 and Eq.~(2.10)]{boucheron2013concentration}, we have that for any $\bbs'\in\ccalS$ and $t>0$,
\alna{
&\nonumber\\[-0.7cm]&
    \mbP\Bigg[
        \sum_{j=1}^B C_j(\bbs') - Bb\,\tenbRtr(\bbs')
        > t
    \Bigg]
    ~\leq~
    e^{
        - \frac{t^2}
            { 2( Bb^2\Rmax + bt/3 ) }
    }.
&\label{eq:bernsteins}\\[-0.7cm]&
\nonumber}
Letting $t = N\Rmax$ and using $Bb \leq N/2$, the exponent in~\eqref{eq:bernsteins} is at most $-3N\Rmax/(5b)$.
Then, since $Bb\,\tenbRtr(\bbs') \leq N\Rmax/2$, we apply the union sum inequality and~\eqref{eq:bernsteins} for
\alna{
&\nonumber\\[-0.7cm]&
    \mbP\left[
        W_1 > \frac{3}{2} N \Rmax
    \right]
    ~\leq~
    {\textstyle \sum_{\bbs'}} \,
    \mbP\Bigg[
        \sum_{j=1}^B C_j(\bbs') - Bb\,\tenbRtr(\bbs')
        > N\Rmax
    \Bigg]
    ~\leq~
    I
    e^{
    -\frac{3N\Rmax}{5b}
    }.
&\label{eq:W1_bound}\\[-0.7cm]&
\nonumber}

We provide a similar bound for $W_2$.
Replacing $\bbs^\ast_{j,k}$ with $\bbs^\ast_{j,k-1}$ in the definition of $C_j(\bbs')$, the same argument yields
\alna{
&\nonumber\\[-0.7cm]&
    \mbP\left[
        W_2 > \frac{3}{2} N \Rmax
    \right]
    ~\leq~
    I
    e^{
    -\frac{3N\Rmax}{5b}
    }.
&\label{eq:W2_bound}\\[-0.7cm]&
\nonumber}
To combine the bounds~\eqref{eq:W1_bound} and~\eqref{eq:W2_bound}, we let $\varsigma := \frac{3}{2} N\Rmax$.
For $W := \max(W_1,W_2)$, we have that
\alna{
&\nonumber\\[-0.6cm]&
    \mbP\left[ W > \varsigma\right]
    ~\leq~
    \mbP\left[ W_1 > \varsigma\right]
    +
    \mbP\left[ W_2 > \varsigma\right]
    ~\leq~
    2 I e^{-\frac{3N\Rmax}{5b}}.
&\label{eq:W_bound}\\[-0.6cm]&
\nonumber}}
We next apply the matrix Freedman inequality~\cite[Corollary 1.3]{tropp2011freedmans} to bound the spectral norm in~\eqref{eq:expgamma_cs}.
Let $\bbM = \black{\sum_{j=1}^B \sum_{k=1}^b} \bbZ_{\black{j,k}}$ so that $\|\bbM\|_2 \leq N$ since $\|\bbZ_{\black{j,k}}\|_2 = \| \bbe_{\black{j,k-1}}\bbe_{\black{j,k}}^\top \|_2 = 1$ for every \black{$j\in[B]$ and $k\in[b]$, and $Bb\leq N$}.
Then, for any $t\geq 0$ and $\varsigma > 0$,
\alna{
&\nonumber\\[-0.6cm]&
    \mbP\left[
        \norm{\bbM}_2 \geq t, W \leq \varsigma
    \right]
    &~\leq~&
    2I 
    e^{ -\frac{ 3t^2 }{ 6\varsigma + 2t } }.
&\nonumber\\[-0.6cm]&
\nonumber
}
Since $\varsigma = \black{\frac{3}{2}} N \Rmax$ as in~\eqref{eq:W_bound}, we define the constant
\alna{
&\nonumber\\[-0.7cm]&
    A
    &~:=~&
    \frac{2}{3} + \sqrt{ \frac{2\varsigma}{ \log 2I } }
    ~=~
    \frac{2}{3} + \sqrt{ \frac{ \black{3} N \Rmax }{ \log 2I } },
&\nonumber\\[-0.7cm]&
\nonumber}
which allows us to bound the expectation $\mbE[ \frac{1}{N} \| \bbM \|_2]$ as
\alna{
&\nonumber\\[-0.7cm]&
    \frac{1}{N} \mbE[ \| \bbM \|_2]
    &\,=\,&
    \frac{1}{N}
    \int_0^N 
    \mbP\left[
        \norm{\bbM}_2 \geq t
    \right] dt
&\nonumber\\&
    &\,=\,&
    \frac{1}{N}
    \int_0^{N} 
    \mbP\left[
        \norm{\bbM}_2 \geq t, W\leq \varsigma
    \right] dt
&\nonumber\\&
    && \quad
    + \frac{1}{N} \int_0^N 
    \mbP\left[
        \norm{\bbM}_2 \geq t, W > \varsigma
    \right] dt
&\nonumber\\&
    &\,\leq\,&
    \frac{A \log 2I }{ N }
    + 
    \frac{ 2I }{N}
    \int_{A \log 2I}^N 
    e^{ -\frac{3t^2}{6\varsigma + 2t} }dt
    + \mbP[W > \varsigma ].
&\nonumber\\[-0.7cm]&
\nonumber}
Then, by the definition of $A$ and the inequality in~\eqref{eq:W_bound},
\alna{
&\nonumber\\[-0.7cm]&
    \frac{1}{N} \mbE[ \| \bbM \|_2]
    &~\leq~&
    \frac{A \log 2I }{ N }
    + 
    \frac{ 2I }{N}
    \int_{A \log 2I}^N e^{-t/A} dt
    + \black{2Ie^{-\frac{3N\Rmax}{5b}}}
&\nonumber\\&
    &~\leq~&
    \frac{ A (\log 2I + 1) }{N}
    + \black{2Ie^{-\frac{3N\Rmax}{5b}}}.
&\nonumber\\[-0.7cm]&
\nonumber}
Given our assumption on $N$, we have that \black{$\frac{3N\Rmax}{5b} \geq \frac{6}{5}\max(3\log I, \log N) \geq \frac{3}{2}\log I + \frac{1}{2}\log N$}, yielding
\alna{
    \black{2Ie^{-\frac{3N\Rmax}{5b}}}
    \leq
    2I 
    e^{ -\frac{3}{2}\log I - \frac{1}{2} \log N }
    ~=~
    \frac{2}{\sqrt{IN}}
    ~\leq~
    2 \sqrt{\frac{\Rmax}{N}},
\nonumber}
where the last inequality holds since $\Rmax \geq 1/I$.
Then, there exists a positive constant $c_1 > 0$ such that
\alna{
&\nonumber\\[-0.7cm]&
    \frac{1}{N} \mbE[ \| \bbM \|_2]
    &~\leq~&
    \frac{ 4 \log 2I }{3N}
    + \sqrt{\frac{ \black{12} \Rmax \log 2I }{ N }}
    + 2 \sqrt{\frac{\Rmax}{N}}
&\nonumber\\&
    &~\leq~&
    c_1 \sqrt{\frac{ \Rmax \log I }{N}},
&\label{eq:spectral_bound}\\[-0.7cm]&
\nonumber}
where the last inequality holds for $I\geq 2$ since $\log 2I \leq 2\log I$, and since $\log I / N \leq \Rmax$ by the assumption on $N$.
Finally, we can combine the nuclear norm bound~\eqref{eq:nuc_bound} and the spectral norm bound~\eqref{eq:spectral_bound} for the inequality~\eqref{eq:expgamma_cs} to get
\alna{
&\nonumber\\[-0.7cm]&
    \mbE[\Gamma_{\ell}]
    &~\leq~&
    c_2 \cdot \black{\sqrt{b}} \cdot \frac{\Qmax}{\Qmin^{3/2}}
    \sqrt{ \frac{2^{\ell} \eta \Rmax K I_0 \log I }{ N } }
    \black{+ \frac{6\Lambda_q b}{N}}
&\nonumber\\&
    &~\leq~&
    \black{
    c_3 \cdot \black{\sqrt{\frac{\log N}{\theta}}} \cdot \frac{\Qmax}{\Qmin^{3/2}}
    \sqrt{ \frac{2^{\ell} \eta \Rmax K I_0 \log I }{ N } }
    }
&\nonumber\\[-0.7cm]&
\nonumber
}
for some \black{constants $c_2,c_3 > 0$}, as desired\black{, where the last inequality holds since $\Lambda_q \leq \Qmax/\Qmin^{3/2}$, $2^{\ell}\eta\mu \geq 1/2$ for $\eta\geq 1/(4\mu)$, and $b \leq N/4$ by the assumption on $N$, so that $6\Lambda_q b/N \leq 3\Lambda_q\sqrt{b/N}$\black{, and since $b \leq 3\log N/\theta$}}.

\section{Proof of Lemma~\ref{lem:dkl_approx}}\label{app:lem2_proof}

We first partition $\ccalC(\eta)$ into a sequence of subsets $\{ \ccalC_{\ell} \}_{\ell \in \naturals}$ defined in~\eqref{eq:C_ell} such that $\bigcup_{\ell=1}^{\infty} \ccalC_{\ell} = \ccalC(\eta)$.
For each $\ell\in\naturals$, we provide a bound on the KL divergence approximation error for all tensors $\htenbQ \in \ccalC_{\ell}$, that is, we bound $\Gamma_{\ell}$ defined in~\eqref{eq:gamma_ell}.
Then, \black{since $\frac{1}{2}\kl(\tenbQtr,\tenbQ) \geq 2^{\ell-2}\eta$ for every $\tenbQ\in\ccalC_\ell$ by the definition of $\ccalC_{\ell}$}, we relate $\Gamma_{\ell}$ to our original bound in~\eqref{eq:dkl_approx_bound} by
\alna{
&\nonumber\\[-.7cm]&
    \black{
    \mbP\bigg[
        \exists\, \tenbQ\in\ccalC(\eta):~
        \big| \klemp(\tenbQtr,\tenbQ) - \kl(\tenbQtr,\tenbQ) \big|
        >
        \frac{1}{2}\kl(\tenbQtr,\tenbQ)
        + \frac{C_1 \Qmax^2 \mu\, \log N}{ \theta^5 \Qmin^3 N }
    \bigg]
    }
&\nonumber\\&
    \,\,
    \leq \!
    \sum_{\ell=1}^{\infty}
    \mbP\!\left[
        \Gamma_{\ell} \! \geq \! 2^{\ell-2}\eta
        +
        \! \frac{C_1 \Qmax^2 \mu\, \black{\log N}}{ \black{\theta^5} \Qmin^3 N }
    \right]
    \! \leq \!
    \sum_{\ell=1}^{\infty}
    \mbP \! \Bigg[
        \Gamma_{\ell} 
        \! \geq \!
        \sqrt{ \frac{2^{\ell} C_1 \Qmax^2 \eta \mu\, \black{\log N}}{ \black{\theta^5} \Qmin^3 N } }
    \Bigg] \!,
&\label{eq:sum_gamma_lower}\\[-.7cm]&
\nonumber}
where the last inequality holds since $2\sqrt{ab} \leq a + b$.
We next show how to bound each term in the sum of~\eqref{eq:sum_gamma_lower}, which we then combine to obtain the upper bound in~\eqref{eq:dkl_approx_bound}.

To this end, we exploit Adamczak's theorem~\cite{radoslaw2008tail}, where for any $t\geq 1$, there exists a constant $L>0$ such that
\alna{
    \mbP 
    \bigg[ \Gamma_{\ell} \geq L \mbE[\Gamma_{\ell}] + 
    \!
    \frac{t}{N} 
    \!
    \bigg]
    \!
    \leq
    L
    e^{
        - \! \frac{t}{L} \min \! \Big( \frac{t}{ N\nu }, \frac{ \mbE[T_2] }{ \tau^3 a \log N } 
        \!
        \Big) 
    },
\label{eq:adamczak}
}
where $T_j$ denotes the $j$-th splitting time of the Markov chain,
$\tau$ bounds the Orlicz norm $\|\cdot\|_{\psi}$ of the splitting times $T_1$ and $T_2$, $\nu$ is the ``asymptotic weak variance'' of the chain, and $a$ bounds the magnitude of each term of the sum in $\Gamma_{\ell}$~\cite{radoslaw2008tail}.
We remove dependence on $\tau$, $a$, $\mbE[T_2]$, and $\nu$ by defining and bounding them below.
{\color{black}\black{Recall from Section~\ref{Ss:problem} that the true chain} satisfies the minorization condition
\alna{
&\nonumber\\[-0.7cm]&
    \tenbPtr(\bbs,\cdot)
    ~\geq~
    \theta \, \ccalU(\cdot)
    \quad
    \forall \bbs\in\ccalS,
&\nonumber\\[-0.7cm]&
\nonumber}
\black{where $\theta = I\Qmin/(I_0\Rmax) \in (0,1]$ and $\ccalU$ is the uniform distribution on $\ccalS$.}
Since this minorization holds for every $\bbs\in\ccalS$, the split chain of~\cite{radoslaw2008tail} regenerates at every step independently with probability $\theta$, that is, the next state is drawn from $\ccalU$ regardless of the current one.
The splitting times $\{T_j\}_{j\geq 1}$ are thus i.i.d. geometric random variables with $\mbP[T_j = t] = \theta(1-\theta)^{t-1}$ for $t\in\naturals$, irrespective of the distribution of $\bbs_0$.
Therefore, $\mbE[T_2] = 1/\theta$ and $\mbE[T_2^2] = (2-\theta)/\theta^2 \leq 2/\theta^2$.
Moreover, for $\lambda = 2/\theta$ and $j=1,2$, we have that
\alna{
&\nonumber\\[-0.7cm]&
    \mbE\big[ e^{T_j/\lambda} \big]
    ~=~
    \frac{\theta e^{\theta/2}}{1-(1-\theta)e^{\theta/2}}
    ~\leq~
    2,
&\nonumber\\[-0.7cm]&
\nonumber}
where the inequality is equivalent to $e^{\theta/2} \leq (1-\theta/2)^{-1}$, which holds since $e^{-y}\geq 1-y$ for all $y\in\reals$.
Thus, for $j=1,2$ we let
\alna{
&\nonumber\\[-0.65cm]&
    \tau
    &\,:=\,&
    \frac{2}{\theta}
    \,\geq\,
    \inf\Big\{ \lambda>0 :~ \mbE\big[  e^{T_j/\lambda} \big] \leq 2 \Big\}
    \,=:\,
    \| T_j \|_{\psi}.
&\nonumber\\[-0.65cm]&
\nonumber }}%
Recall the notation $\bbdelta_n = (\bbs_{n-1},\bbs_n)$ from the proof of Lemma~\ref{lem:bound_expgamma}.
Then, by assumption \black{\textbf{AS3}} and the definition of $\ccalC(\eta)$, we let 
\alna{
&\nonumber\\[-0.7cm]&
    \bigg|
        \frac{1}{N} \sum_{n=1}^N
        \log \frac{ \tenbQtr(\bbdelta_{n}) }{ \htenbQ(\bbdelta_{n}) }
        -
        \mbE\bigg[
            \log \frac{ \tenbQtr(\bbdelta_{n}) }{ \htenbQ(\bbdelta_{n}) }
        \bigg]
    \bigg|
&\nonumber\\&
    \qquad\quad
    ~\leq~
    \bigg|
        \frac{1}{N} \sum_{n=1}^N
        \log \frac{ \tenbQtr(\bbdelta_{n}) }{ \htenbQ(\bbdelta_{n}) }
    \bigg|
    +
    \bigg|
        \mbE\bigg[
            \log \frac{ \tenbQtr(\bbdelta_{n}) }{ \htenbQ(\bbdelta_{n}) }
        \bigg]
    \bigg|
&\nonumber\\&
    \qquad\quad
    ~\leq~
    2\log{\textstyle\frac{\Qmax}{\Qmin}}
    ~=:~
    a
&\nonumber\\[-0.7cm]&
\nonumber }
for every $\htenbQ \in \ccalC_{\ell} \subseteq \ccalC(\eta)$ and $n\in[N]$.
{\color{black}For brevity, let $\Lambda_q := \log(\Qmax/\Qmin)$, so that $a = 2\Lambda_q$.
Since each centered summand in $\Gamma_{\ell}$ is bounded in magnitude by $a$, we bound the variance $\nu$ as
\alna{
&\nonumber\\[-0.7cm]&
    \nu
    &\,\leq\,&
    \sup_{\barbelow{\scriptstyle \hbQ} \in \ccalC_{\ell}}
    {\rm Var} \Bigg[
        \sum_{n=T_1+1}^{T_1+T_2}
        \log \frac{ \tenbQtr(\bbdelta_{n}) }{ \htenbQ(\bbdelta_{n}) }
        -
        \mbE\Bigg[
            \log \frac{ \tenbQtr(\bbdelta_{n}) }{ \htenbQ(\bbdelta_{n}) }
        \Bigg]
    \Bigg]
    \frac{1}{\mbE[T_2]}
&\nonumber\\&
    &\,\leq\,&
    \theta
    \sum_{j=1}^\infty
    4 j^2 \Lambda_q^2 \, \mbP[T_2=j]
    =
    4 \theta \Lambda_q^2 \, \mbE[T_2^2]
    \leq
    \frac{8 \Lambda_q^2}{\theta}.
&\nonumber\\[-0.7cm]&
\nonumber}
Since $\mbE[T_2]/(\tau^3 a \log N) = \theta^2/(16\Lambda_q\log N)$, replacing $\tau$, $a$, $\mbE[T_2]$, and the bound on $\nu$ in~\eqref{eq:adamczak} yields
\alna{
&\nonumber\\[-0.7cm]&
    \mbP\bigg[
        \Gamma_{\ell} \geq L\mbE[\Gamma_{\ell}]
        +
        \frac{t}{N}
    \bigg]
    \leq
    L e^{
        -\frac{t}{L}
        \min\Big(
            \frac{\theta t}{ 8 N \Lambda_q^2 }, \frac{ \theta^2 }{ 16 \Lambda_q \log N }
        \Big)
    }.
&\nonumber\\[-0.7cm]&
\nonumber}
Thus, for any $u>0$, choosing $t = \max\big( \Lambda_q\sqrt{8LNu/\theta},\, 16L\Lambda_q u\log N/\theta^2 \big)$ makes the exponent at most $-u$, which yields
\alna{
&\nonumber\\[-0.6cm]&
    \mbP\left[
        \Gamma_{\ell}
        \geq
        L\mbE[\Gamma_{\ell}]
        +
        \Lambda_q \sqrt{ \frac{ 8 L u }{ \theta N } }
        +
        \frac{ 16 L \Lambda_q u \log N }{ \theta^2 N }
    \right]
    \leq
    Le^{-u}.
&\nonumber\\[-0.6cm]&
\nonumber}
We let $u = \sqrt{ 2^{\ell} \eta \mu } \geq 1/\sqrt{2}$, where the inequality holds since $\eta \geq 1/(4\mu)$ and $\ell\geq 1$.
Then, since $\theta \leq 1$ and $\log N \leq \sqrt{N}$, the two deviation terms above are bounded by $20(L+1)\Lambda_q u/(\theta^2\sqrt{N})$, so that with~\eqref{eq:expgamma_bound},
\alna{
&\nonumber\\[-0.6cm]&
    Le^{-u}
    &~\geq~&
    \mbP\left[
        \Gamma_{\ell} \geq L\mbE[\Gamma_{\ell}]
        +\frac{20 (L+1) \Lambda_q u}{\theta^2\sqrt{N}}
    \right]
&\nonumber\\&
    &~\geq~&
    \mbP\Bigg[
        \Gamma_{\ell} \geq
        \bigg(
            \frac{ C' L \black{\sqrt{\log N/\theta}}\, \Qmax }{ \Qmin^{3/2} }
            +
            \frac{ 20 (L+1) \Lambda_q }{ \theta^2 }
        \bigg)
        \sqrt{ \frac{ 2^{\ell} \eta \mu } { N } }
    \Bigg]
&\nonumber\\&
    &~\geq~&
    \mbP\Bigg[
        \Gamma_{\ell} \geq
        \bigg(
            C' L \black{\sqrt{\log N/\theta}} + \frac{ 20 (L+1) }{ \theta^2 }
        \bigg)
        \cdot \frac{\Qmax}{\Qmin^{3/2}} \cdot
        \sqrt{ \frac{ 2^{\ell} \eta \mu } { N } }
    \Bigg]
&\nonumber\\&
    &~\geq~&
    \mbP\Bigg[
        \Gamma_{\ell} \geq
        \frac{\Qmax}{\Qmin^{3/2}}
        \sqrt{ \frac{ 2^{\ell} C_1 \eta \mu\, \black{\log N} } { \black{\theta^5} N } }
    \Bigg],
&\nonumber\\[-0.6cm]&
\nonumber}
since $\Lambda_q \leq \Qmax/\Qmin^{3/2}$, $\theta \leq 1$, \black{and $\log N \geq \theta$}, where $C_1 := (C'L + 20(L+1))^2$ is a universal constant.
Thus, we obtain the desired high probability lower bound on $\Gamma_{\ell}$ from~\eqref{eq:sum_gamma_lower} for a given $\ell\in\naturals$.}

We can then bound the sum over all $\ell \in \naturals$ as
\alna{
&\nonumber\\[-0.7cm]&
    \sum_{\ell=1}^{\infty}
    \mbP\Bigg[
        \Gamma_{\ell} \geq 
        \frac{\Qmax}{\Qmin^{3/2}}
        \sqrt{ \frac{ 2^{\ell} C_1 \eta \mu\, \black{\log N} } { \black{\theta^5} N } }
    \Bigg]
    ~\leq~
    \sum_{\ell=1}^{\infty}
    L 
    e^{- \sqrt{ 2^{\ell} \eta \mu }}
&\nonumber\\&
    \qquad
    \,\leq\,
    \sum_{\ell=1}^{\infty}
    (Le)
    e^{- \sqrt{ (2\ell + 1) \eta \mu }}
    \,\leq\,
    Le
    \int_{0}^{\infty}
    e^{-\sqrt{(2t+1)\eta \mu}}
    dt
&\nonumber\\&
    \qquad
    \,=\,
    \frac{Le(\sqrt{\eta \mu} + 1)}{\eta \mu}
    e^{-\sqrt{\eta\mu}}
    \,\leq\,
    \frac{3Le}{4} e^{-\sqrt{\eta\mu}}
    \,\leq\,
    (Le) e^{-\sqrt{\eta\mu}},
&\label{eq:sum_gamma_upper}\\[-0.7cm]&
\nonumber}
where we use the fact that $e^{ -\sqrt{2^{\ell}} } \leq e^{ -\sqrt{2\ell} }$ for every $\ell \in \naturals$, and the second last inequality arises since $\eta \geq 1/(4\mu)$.
We combine~\eqref{eq:sum_gamma_lower} and~\eqref{eq:sum_gamma_upper} for our result in~\eqref{eq:dkl_approx_bound} for $C_2 = Le$.

\section{Proof of Theorem~\ref{thm::stationarity}}\label{app::thm_stationarity_proof}

Since MarkovCPD is based on the algorithm BrasCPD in~\cite[Alg. 1]{fu2020block}, we need only verify that our modifications to BrasCPD do not violate the conditions required to guarantee the convergence of BrasCPD in~\cite{fu2020block}: (i) we include the normalization factor $\bblambda$, (ii) we minimize the KL divergence instead of a LS objective, and (iii) we introduce a penalty $h$.

Observe that while BrasCPD does not explicitly include the normalization factor $\bblambda$, we may treat $\bblambda \in \reals^{1 \times K}$ as an additional factor matrix, which does not alter the convergence result.
Thus, we consider the remaining modifications: First, we replace the LS objective with $\ccalL(\tenbQ,\tenbR,\tenbR')$, and second, we require two sets of randomly sampled fibers $\fibVd,\fibUd$ as opposed to only requiring $\fibVd$ as in~\cite{fu2020block}.
The convergence of BrasCPD requires three assumptions, which we prove for MarkovCPD.

\begin{myassumption}\label{assump:brascpd}
    BrasCPD converges if:
    \begin{itemize}[ left=15pt .. 25pt, noitemsep]
        \item[\textbf{\textup{B1}}] 
            The gradient estimates $\bbG_d,\bbG'_d,\bbg$ are unbiased \black{up to a positive scaling $c_m$}, with
            \alna{
            &\nonumber\\[-0.7cm]&
                \black{c_m} \nabla_{\bbQ_d} \ccalL(\tenbQ,\tenbR,\tenbR')
                =
                \mbE_{ \fibUd, \fibVd }[\bbG_d]
                \quad
                \forall d\in[D]
            &\nonumber\\[-0.7cm]&
            \nonumber}
            for fibers $\fibUd$ and $\fibVd$ sampled uniformly at random, with analogous conditions for $\bblambda$, $\bbQ'_d$ for all $d\in[D]$.
        \item[\textbf{\textup{B2}}] 
            The gradient estimates $\bbG_d,\bbG'_d,\bbg$ have bounded variance, that is, for some $\sigma > 0$,
            \alna{
            &\nonumber\\[-0.7cm]&
                \mbE\left[
                    \| \bbG_d - \nabla_{\bbQ_d} \ccalL(\tenbQ,\tenbR,\tenbR') \|_F^2
                \right]
                \leq \sigma^2
                \quad
                \forall d\in[D],
            &\nonumber\\[-0.7cm]&
            \nonumber}
            with analogous conditions for $\bblambda$, $\bbQ'_d$ for all $d\in[D]$.
        \item[\textbf{\textup{B3}}] 
            Each partial gradient $\nabla_{\bbA}\ccalL(\tenbQ,\tenbR,\tenbR')$ is $L_{\bbA}$-Lipschitz continuous for all $\bbA \in \{ \bblambda \} \cup \ccalQ \cup \ccalQ'$.
    \end{itemize}
\end{myassumption}

For \textbf{B1} of Assumption~\ref{assump:brascpd}, recall that the sampled fiber sets $\fibVd$ and $\fibUd$ are independent, allowing the reformulation
\alna{
&\nonumber\\[-0.7cm]&
    \mathbb{E}_{\bbf_d^{\scriptscriptstyle \rm V}, \bbf_d^{\scriptscriptstyle \rm U}} [\bbG_d] 
    &=&
    -\frac{1}{F}\mathbb{E}_{\bbf_d^{\scriptscriptstyle \rm V}} \Bigg[
    \bigg[\frac{ \mat_{d}(\ttenbQ) }{ \bbV_d\bbQ_d^\top }\bigg]^\top
    \!\!
    \FibVd \bbV_d\Bigg]
    &\nonumber\\&
    &&
    + \frac{\gamma}{F} \mathbb{E}_{\bbf_d^{\scriptscriptstyle \rm U}} \left[
    \big(\bbQ_d \bbU_d^\top - \bbQ'_d \bbU_d^{\prime\top} \big) 
    \FibUd
    \bbU_d \right].
&\label{eq:gradient_expect}\\[-0.6cm]&
\nonumber}
For a given $i \in [I^2/I_d]$, observe that $\mbE[\fibVd(i)] = F / (I^2/I_d)$.
We then consider the first term of~\eqref{eq:gradient_expect},
\alna{
&\nonumber\\[-0.7cm]&
    -\frac{1}{F}\mathbb{E}_{\bbf_d^{\scriptscriptstyle \rm V}} \Bigg[
        \bigg[\frac{ \mat_{d}(\ttenbQ) }{ \bbV_d\bbQ_d^\top }\bigg]^\top 
        \!\!
        \FibVd \bbV_d
    \Bigg]
    &\nonumber\\&
    \quad
    \qquad
    =
    -\frac{1}{F}  
    \sum_{i = 1}^{I^2 / I_d} 
    \mathbb{E}_{\bbf_d^{\scriptscriptstyle \rm V}(i)} 
    \big[ \bbf_d^{\scriptscriptstyle \rm V}(i) \big] 
    \bigg[\frac{ \mat_{d}(\ttenbQ)(i, :) }{ \bbV_d(i, :)\bbQ_d^\top }\bigg]^\top 
    \!\!
    \bbV_d(i, :)
    &\nonumber\\&
    \quad
    \qquad
    =
    -\frac{1}{F}  \sum_{i = 1}^{I^2 / I_d} 
    \frac{F}{I^2 / I_d} \bigg[\frac{ \mat_{d}(\ttenbQ)(i, :) }{ \bbV_d(i, :)\bbQ_d^\top }\bigg]^\top \bbV_d(i, :)
    &\nonumber\\&
    \quad
    \qquad
    =
    -\frac{I_d}{I^2}  \bigg[\frac{ \mat_{d}(\ttenbQ) }{ \bbV_d\bbQ_d^\top }\bigg]^\top \bbV_d,
&\nonumber\\[-0.7cm]&
\nonumber}
which is a rescaling of the gradient $\nabla_{\bbQ_d} f(\tenbQ)$.
Similarly, for the second term in~\eqref{eq:gradient_expect}, we have that
\alna{
&\nonumber\\[-0.7cm]&
    \frac{\gamma}{F} \mathbb{E}_{\bbf_d^{\scriptscriptstyle \rm U}} \left[
    \big(\bbQ_d \bbU_d^\top - \bbQ'_d \bbU_d^{\prime\top} \big) 
    \FibUd
    \bbU_d \right]
&\nonumber\\&
    ~~
    =
    \frac{\gamma}{F}  \sum_{i=1}^{I / I_d} 
    \mathbb{E}_{\bbf_d^{\scriptscriptstyle \rm U}(i)} \! \left[ \bbf_d^{\scriptscriptstyle \rm U}(i) \right]
    \!
    \big(\bbQ_d \bbU_d^\top(i, :) - \bbQ'_d \bbU_d^{\prime\top} (i, :) \big) 
    \bbU_d(i, :)
&\nonumber\\&
    ~~
    =
    \frac{\gamma}{F}  \sum_{i=1}^{I / I_d} \frac{F}{I / I_d}
    \big(\bbQ_d \bbU_d^\top(i, :) - \bbQ'_d \bbU_d^{\prime\top} (i, :) \big) 
    \bbU_d(i, :)
&\nonumber\\&
    ~~
    =
    \frac{\gamma I_d}{I} 
    \big(\bbQ_d \bbU_d^\top - \bbQ'_d \bbU_d^{\prime\top} \big) 
    \bbU_d,
&\nonumber\\[-0.7cm]&
\nonumber}
which is similarly a rescaling of the gradient $\nabla_{\bbQ_d} h(\tenbR,\tenbR')$ with respect to $\bbQ_d$. 
The same process above can be shown for the gradient of $\ccalL$ with respect to $\bbQ'_d$ or $\bblambda$ for all $d\in[D]$.
\black{Thus, substituting these expressions into~\eqref{eq:gradient_expect}, we have that $\mbE[\bbG_d] = \frac{I_d}{I^2}\big(\nabla_{\bbQ_d} f(\tenbQ) + I\,\nabla_{\bbQ_d} h(\tenbR,\tenbR')\big)$, that is, a scaled gradient of $\ccalL$ with $\gamma$ rescaled to $\gamma'=I\gamma$, which under the convention in Section~\ref{Ss:algo} we denote by $\nabla_{\bbQ_d}\ccalL$. Analogous steps yield $\mbE[\bbG'_d] = \frac{I_d}{I^2}\nabla_{\bbQ'_d}\ccalL$ and $\mbE[\bbg] = \frac{1}{I^2}\nabla_{\bblambda}\ccalL$.}
Thus, \textbf{B1} of Assumption~\ref{assump:brascpd} is satisfied.

The second condition \textbf{B2} of Assumption~\ref{assump:brascpd} holds trivially for $\alpha > 0$ and $\beta < 1$ since $\ccalP_{\scriptscriptstyle \bbDelta}$ in~\eqref{eq:prox_simp} projects columns of its arguments onto the strict interior of the probability simplex. \black{Moreover, the iterates are bounded since they lie in this set, and $\ccalP_{\scriptscriptstyle \bbDelta}$ is the proximal operator of its indicator function, which is closed, proper, and convex.}
Therefore, $\bbG_d$, $\bbG'_d$ and $\bbg$ as defined in \eqref{eq:grad_q} and \eqref{eq:grad_lambda} are all bounded rational functions.
\black{For \textbf{B3}, observe that for $\alpha>0$ every entry of a feasible $\tenbQ$ satisfies $\tenbQ(\bbs,\bbs')\geq K\alpha^{2D+1}>0$, so $\ccalL$ is twice continuously differentiable on a neighborhood of the compact feasible set. Its blockwise Hessians are thus bounded on this set, and each partial gradient of $\ccalL$ is Lipschitz continuous.}
\black{Since $\mbE[\bbG_m^{(k)}] = c_m\nabla_{\bbS_m}\ccalL^{(k)}$ with fixed $c_m>0$, each update of Algorithm~\ref{alg:markovcpd} is a BrasCPD update of $\ccalL$ with block step size $c_m\omega^{(k)}$, which still satisfies~\eqref{eq:assump_alpha}, so the proof of~\cite[Proposition~2]{fu2020block} carries over.}
Since Assumptions~\black{\ref{ass::stepsize}, \ref{ass::variance},} and~\ref{assump:brascpd} hold for MarkovCPD, we may apply Proposition~2 of~\cite{fu2020block} to establish the convergence of MarkovCPD, as desired.

\bibliography{bibfile}

\end{document}

%% file: figs/fig1a_jmlr.tex
\begin{tikzpicture}[baseline,scale=.92,trim axis left, trim axis right]

\pgfplotstableread{data/sample_table_07-10.csv}\errtable

\begin{loglogaxis}[
    xlabel={(a) Number of samples $N$},
    xmin=1e2,
    xmax=1e5,
    ylabel={$\klemp(\tenbPtr,\htenbP)$},
    grid style=densely dashed,
    grid=both,
    legend style={
        at={(.5, 1.02)},
        anchor=south},
    legend columns=3,
    width=170,
    height=140,
    label style={font=\small},
    tick label style={font=\small}
    ]

    \addplot[Black, mark=x, mark size=2.5pt, solid] 
        table [x=samples, y=emp] {\errtable};
    
    \addplot[black!25!Gold2, mark=square, mark size=2pt, solid] 
        table [x=samples, y=sm_K7] {\errtable};
    \addplot[black!5!Gold2, mark=square, mark size=2pt, densely dotted] 
        table [x=samples, y=sm_K13] {\errtable};
    
    \addplot[black!50!Green2, mark=diamond, mark size=2.5pt, solid] 
        table [x=samples, y=dc_K7] {\errtable};
    \addplot[black!15!Green2, mark=diamond, mark size=2.5pt, densely dotted] 
        table [x=samples, y=dc_K13] {\errtable};
    
    \addplot[white!70!Blue2, mark=triangle, mark size=2.5pt, solid] 
        table [x=samples, y=nn_gamma0.0316] {\errtable};
    \addplot[Blue2, mark=triangle, mark size=2.5pt, densely dotted] 
        table [x=samples, y=nn_gamma0.316] {\errtable};
    
    \addplot[white!65!Red2, mark=o, mark size=2pt, solid] 
        table [x=samples, y=fib_K50] {\errtable};
    \addplot[Red2, mark=o, mark size=2pt, densely dotted] 
        table [x=samples, y=fib_K100] {\errtable};

    \legend{Emp., 
            ST-$7$, ST-$13$,
            RC-$7$, RC-$13$,
            NN-$0.03$, NN-$0.3$,
            MCPD-$50$, MCPD-$100$
            }

\end{loglogaxis}

\end{tikzpicture}

%% file: figs/fig1b_jmlr.tex
\begin{tikzpicture}[baseline,scale=.92,trim axis left, trim axis right]

\pgfplotstableread{data/block_table_07-03.csv}\errtable

\begin{axis}[
    xlabel={(b) Dimension size $I_1$},
    xmin=2,
    xmax=14,
    ylabel={$\klemp(\tenbPtr,\htenbP)$},
    grid style=densely dashed,
    grid=both,
    legend style={
        at={(.45, 1.02)},
        anchor=south west},
    legend columns=5,
    width=170,
    height=140,
    label style={font=\small},
    tick label style={font=\small}
    ]

    \addplot[Black, mark=x, mark size=2.5pt, solid] 
        table [x=blocks, y=emp] {\errtable};
    
    \addplot[black!10!Gold2, mark=square, mark size=2pt, solid] 
        table [x=blocks, y=sm] {\errtable};
    
    \addplot[black!20!Green2, mark=diamond, mark size=2.5pt, solid] 
        table [x=blocks, y=dc] {\errtable};
    
    \addplot[Blue2, mark=triangle, mark size=2.5pt, solid] 
        table [x=blocks, y=nn] {\errtable};
    
    \addplot[Red2, mark=o, mark size=2pt, solid] 
        table [x=blocks, y=fib] {\errtable};

    \legend{ 
            Emp.,
            ST,
            RC,
            NN,
            MCPD
            }

\end{axis}

\end{tikzpicture}

%% file: figs/fig1c_jmlr.tex
\begin{tikzpicture}[baseline,scale=.92,trim axis left, trim axis right]

\pgfplotstableread{data/block_table_07-03.csv}\errtable

\begin{axis}[
    xlabel={(c) Number of parameters},
    xmin=1050,
    xmax=2694,
    ylabel={$\klemp(\tenbPtr,\htenbP)$},
    grid style=densely dashed,
    grid=both,
    legend style={
        at={(.5, 1.02)},
        anchor=south},
    legend columns=4,
    width=170,
    height=140,
    label style={font=\small},
    tick label style={font=\small}
    ]
    
    \addplot[black!10!Gold2, mark=square, mark size=2pt, solid] 
        table [x=mat_params, y=sm] {\errtable};
    
    \addplot[black!20!Green2, mark=diamond, mark size=2.5pt, solid] 
        table [x=mat_params, y=dc] {\errtable};
    
    \addplot[Blue2, mark=triangle, mark size=2.5pt, solid] 
        table [x=mat_params, y=nn] {\errtable};
    
    \addplot[Red2, mark=o, mark size=2pt, solid] 
        table [x=ten_params, y=fib] {\errtable};


\end{axis}

\end{tikzpicture}

%% file: figs/fig2a_taxi.tex
\begin{tikzpicture}[baseline,scale=.9,trim axis left, trim axis right]

\pgfplotstableread{data/taxi_table.csv}\errtable

\begin{loglogaxis}[
    xlabel={(a) Number of samples $N$},
    xmin=29338,
    xmax=293389,
    ylabel={KL divergence $\klemp(\tenbPtr,\htenbP)$},
    grid style=densely dashed,
    grid=both,
    legend style={
        at={(.45, 1.02)},
        anchor=south},
    legend columns=3,
    width=160,
    height=140,
    label style={font=\small},
    tick label style={font=\small}
    ]

    \addplot[Black, mark=x, mark size=2.5pt, solid] 
        table [x=samples, y=emp] {\errtable};
    
    \addplot[black!25!Gold2, mark=square, mark size=2pt, solid] 
        table [x=samples, y=sm_K4] {\errtable};
    \addplot[black!5!Gold2, mark=square, mark size=2pt, densely dotted] 
        table [x=samples, y=sm_K8] {\errtable};
    
    \addplot[black!50!Green2, mark=diamond, mark size=2.5pt, solid] 
        table [x=samples, y=dc_K4] {\errtable};
    \addplot[black!15!Green2, mark=diamond, mark size=2.5pt, densely dotted] 
        table [x=samples, y=dc_K8] {\errtable};
    
    \addplot[white!70!Blue2, mark=triangle, mark size=2.5pt, solid] 
        table [x=samples, y=nn_gamma0.0316] {\errtable};
    \addplot[Blue2, mark=triangle, mark size=2.5pt, densely dotted] 
        table [x=samples, y=nn_gamma0.316] {\errtable};
    
    \addplot[white!65!Red2, mark=o, mark size=2pt, solid] 
        table [x=samples, y=fib_K20] {\errtable};
    \addplot[Red2, mark=o, mark size=2pt, densely dotted] 
        table [x=samples, y=fib_K40] {\errtable};

    \legend{Emp., 
            ST-$4$, ST-$8$,
            RC-$4$, RC-$8$,
            NN-$0.03$, NN-$0.3$,
            MCPD-$20$, MCPD-$40$
            }

\end{loglogaxis}

\end{tikzpicture}